%% file: main.tex
\documentclass[letterpaper]{article}
\usepackage[table]{xcolor}
\usepackage{seco-preprint}
\usepackage[hyphens]{url}
\usepackage{graphicx}
\usepackage{natbib}
\usepackage{caption}
\usepackage{algorithm}
\usepackage{algpseudocode}
\usepackage{newfloat}
\usepackage{listings}
\DeclareCaptionStyle{ruled}{labelfont=normalfont,labelsep=colon,strut=off}
\floatstyle{ruled}
\newfloat{listing}{tb}{lst}{}
\floatname{listing}{Listing}

\usepackage{booktabs}
\usepackage{booktabs}
\usepackage{newfloat}
\usepackage{amsmath}
\usepackage{booktabs}
\usepackage{adjustbox}
\usepackage{multirow}
\usepackage{amssymb}
\usepackage{dblfloatfix}
\usepackage{placeins}
\usepackage{booktabs}
\usepackage{caption}
\usepackage{subcaption}
\usepackage{array}
\usepackage{arydshln}
\usepackage{siunitx}
\usepackage{dsfont}

\definecolor{mycolor_1}{RGB}{226, 246, 249} 

\definecolor{mycolor_darkblue}{RGB}{166, 202, 236}
\definecolor{mycolor_darkgreen}{RGB}{118, 197, 99}
\definecolor{mycolor_darkred}{RGB}{255, 191, 128}
\definecolor{mycolor_darkpink}{RGB}{245, 169, 176}

\definecolor{mycolor_lightblue}{RGB}{231, 247, 253}
\definecolor{mycolor_lightgreen}{RGB}{239, 251, 240}
\definecolor{mycolor_lightred}{RGB}{253, 246, 241}
\definecolor{mycolor_lightpink}{RGB}{253, 245, 252}

\usepackage{titletoc}

\usepackage{listings}
\usepackage[most]{tcolorbox}
\usepackage{needspace}
\tcbuselibrary{listings,breakable,skins}

\lstdefinelanguage{udiff}{
  morecomment=[f][\color{red!70!black}]{-},
  morecomment=[f][\color{green!50!black}]{+},
  morecomment=[f][\color{blue!60!black}]{@@},
  morecomment=[f][\color{gray!70}]{---},
  morecomment=[f][\color{gray!70}]{+++},
}

\lstdefinestyle{promptdiff}{
  language={},
  basicstyle=\ttfamily\scriptsize,
  columns=fullflexible,
  showstringspaces=false,
  breaklines=true,
  breakatwhitespace=false,
  tabsize=2,
  numbers=none,
  breakindent=0pt,
}

\newtcblisting{PromptDiffBoxGray}[2][]{enhanced,
  breakable,
  colback=black!2,
  colframe=black!35,
  boxrule=0.35pt,
  arc=1.2mm,
  left=1.2mm,right=1.2mm,top=0.8mm,bottom=0.8mm,
  fonttitle=\bfseries\footnotesize,
  title={#2},
  listing only,
  listing options={
  style=promptdiff,
  escapeinside={(*@}{@*)}
  },
  #1
}

\newtcblisting{PromptDiffBoxBlue}[2][]{enhanced,
  breakable,
  colback=mycolor_lightblue,
  colframe=mycolor_darkblue,
  boxrule=0.35pt,
  arc=1.2mm,
  left=1.2mm,right=1.2mm,top=0.8mm,bottom=0.8mm,
  fonttitle=\bfseries\footnotesize,
  title={#2},
  listing only,
  listing options={
  style=promptdiff,
  escapeinside={(*@}{@*)}
  },
  #1
}

\definecolor{note_color_1}{RGB}{150, 0, 0}

\title{When Unknowns Share the Domain: Semantic Exit Competition for CLIP-Based Open-Set Test-Time Adaptation}

\author{
    Yongguang Li\textsuperscript{\rm 1,\rm2},
    Jindong Li\textsuperscript{\rm 4},
    He Kong\textsuperscript{\rm 1,\rm2},
    Runliang Niu\textsuperscript{\rm 1,\rm2},
    QianLi Xing\textsuperscript{\rm 3},
    Qi Wang\textsuperscript{\rm 1,\rm2},
}

\affiliations{
    \textsuperscript{\rm 1}School of Artificial Intelligence, Jilin University,\\
    \textsuperscript{\rm 2}Engineering Research Center of Knowledge-Driven Human-Machine Intelligence, Ministry of Education, China\\
    \textsuperscript{\rm 3}College of Computer Science and Technology, Jilin University, Changchun, Jilin,
130012, China.\\
    \textsuperscript{\rm 4}The Hong Kong University of Science and Technology (Guangzhou)\\
    \textsuperscript{\rm 1,2,3}
    \{ygli25, konghe,niurl19\}@mails.jlu.edu.cn, \{qiwang, qianlixing\}@jlu.edu.cn\\
    \textsuperscript{\rm 4}jli839@connect.hkust-gz.edu.cn

}

\begin{document}

\maketitle
\thispagestyle{empty}

\begin{abstract}
Open-set test-time adaptation requires a model to recognize known classes, reject unknown samples, and reliably adapt online to an unlabeled test stream.
Existing CLIP-based OS-TTA methods are typically evaluated using cross-dataset unknown samples, where dataset-specific differences may provide shortcuts for rejection and thus hinder adequate assessment of task-relevant unknown classes that are semantically close to known ones.
To address this limitation, we establish a within-dataset OS-TTA evaluation protocol on 11 benchmarks widely used in CLIP-based TTA. Our experiments show that semantically related unknown samples can strongly align with known-class text prototypes, leading to high known-class confidence and potentially contaminating subsequent online adaptation. 
We therefore propose Semantic Exit Competition (SECO), a framework that complements the known label space with task-relevant semantic exits and lets them compete with known-class explanations. Its Retention--Risk Competition (RRC) module jointly measures global known-space retention and local attraction to the most competitive semantic exits, producing an instance-wise open-set decision. The Selective Residual Memory Correction (RMC) module further maintains reliable known and unknown visual memories, filters ambiguous samples during memory admission, and contrasts their support to recalibrate subsequent predictions using only previously observed test samples. 
SECO keeps all CLIP parameters frozen and requires no target annotations or parameter updates. Across the 11 within-dataset benchmarks, it achieves the best average performance of 65.01\% HOS and 82.96\% AUROC, while remaining highly competitive under a conventional cross-dataset protocol.

\end{abstract}

\input{sections/introduction_v2}
\input{sections/method_v3}

\input{sections/experiments}

\FloatBarrier
\bibliographystyle{seco-author-year}
\bibliography{main}

\clearpage
\setcounter{secnumdepth}{2}  
\renewcommand{\thesection}{\Alph{section}}
\renewcommand{\thesubsection}{\thesection.\arabic{subsection}}

\input{sections/appendix}

\end{document}

%% file: sections/introduction_v2.tex
\section{Introduction}

Vision-language models such as CLIP~\cite{2021_icml_CLIP} learn a shared image-text embedding space, in which textual class prototypes support open-vocabulary zero-shot recognition~\cite{2026_tpami_clip_da_dg}.
Building on this capability, recent CLIP-based TTA methods~\cite{2025_ijcv_tta_survey,2025_nips_dota,2022_nips_tpt} treat a downstream benchmark as an unlabeled target distribution and adapt predictors online from the incoming test stream, without access to pretraining data or target annotations. However, these methods typically assume a closed label space in which every test sample belongs to a predefined known class. This assumption often fails in real-world deployments, where unknown categories may also appear in the test stream, motivating CLIP-based open-set test-time adaptation (OS-TTA)~\cite{2025_tmlr_rosita}.

\begin{figure}[!t]
    \centering
    \includegraphics[width=0.99\linewidth]{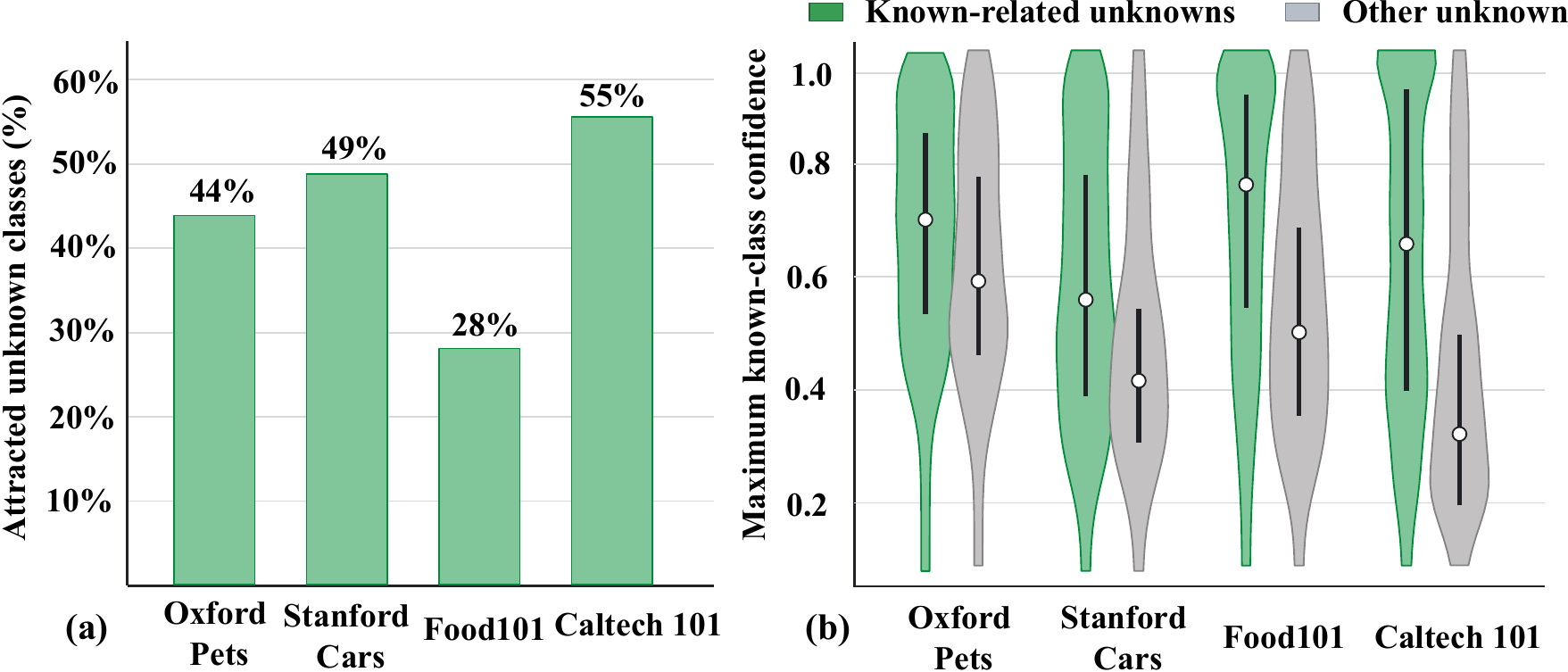}
\caption{Semantically related unknowns under the default split. A class is identified if at least 50\% of its samples share a top-3 text-semantic known neighbor. (a) Fraction of unknown classes satisfying this criterion. (b) Maximum known-class confidence versus other unknowns; violins, bars, and dots show distributions, interquartile ranges, and medians.}
    \label{fig:fig1}
\end{figure}

Existing studies on CLIP-based OS-TTA~\cite{2026_cvpr_doco,2025_iclr_zs_ntta} commonly adopt cross-dataset evaluation protocols, in which samples from an external dataset are mixed into the target test stream and treated as unknown-class samples. Under this protocol, most methods follow the conventional out-of-distribution (OOD) rejection paradigm~\cite{2024_ijcv_ood_survey,2022_nips_MCM}: they construct a decision boundary based on known-class similarities, confidence scores, or their derivatives~\cite{2020_nips_energy}, and identify samples that deviate from known-class decision regions as unknown. Although such protocols effectively evaluate the ability of a model to handle both domain and semantic shifts~\cite{2021_iccv_Semantically_coherent_ood}, external OOD datasets may also differ from the target data in style, background, and acquisition process, thereby providing dataset-specific cues for unknown detection. \textit{\textbf{Consequently, these protocols may not fully capture another complementary and practically important scenario. In task-specific deployments, unknown samples may not be arbitrary anomalous inputs, but rather task-relevant categories that are not covered by the predefined label space. }} For example, a pet recognition system may encounter previously unseen pet breeds, while a vehicle recognition system may encounter new vehicle models. The strong visual or semantic relationships between these unknown categories and the known classes pose a new challenge to OS-TTA methods that rely solely on the decision space induced by known classes.

To investigate this scenario, we establish a within-dataset OS-TTA evaluation protocol on 11 benchmarks widely used in CLIP-based TTA.
As shown in Fig.~\ref{fig:fig1}, some unknown categories are semantically close to known classes.
Their samples can therefore be easily aligned with related known-class prototypes in CLIP's semantic representation space, yielding substantially higher known-class confidence than other unknown samples. 
For such samples, a high known-class response merely indicates which known category receives the strongest support within the known label space; \textbf{\textit{it does not establish that the sample truly belongs to that category. Moreover, existing OS-TTA methods may treat these samples as reliable observations for updating memories, prototypes, or test-time prompts, thereby further reinforcing erroneous mappings.}}
These observations suggest that responses within the known label space alone are insufficient for reliable open-set recognition. The model must additionally introduce alternative semantic explanations beyond the known label space, allow them to compete directly with known-class explanations, and prevent unreliable predictions from contaminating subsequent online adaptation.

To address these challenges, we propose Semantic Exit Competition (SECO), a CLIP-based OS-TTA framework that
complements the known label space with task-relevant but semantically distinct concepts, which we term semantic exits.
SECO further calibrates their competition with known-class explanations using evidence from previously observed test samples.
Specifically, SECO consists of two complementary modules. \textit{\textbf{(i)}} Retention--Risk Competition (RRC) addresses open-set recognition for each individual test sample by explicitly constructing a space of semantic exits. It determines whether a sample should be retained in the known label space through competition between known-class explanations and semantic exits, considering both global known-space retention and local attraction to the most competitive exits. \textbf{\textit{(ii)}} Selective Residual Memory Correction (RMC) is designed for the online-streaming nature of OS-TTA. 
It adaptively corrects the current prediction using accumulated, highly reliable visual evidence from both known and unknown samples, continuously recalibrating the known–exit competition and reducing the interference of semantically related unknown samples with subsequent adaptation.
SECO does not update the parameters of CLIP and achieves instance-level open-set test-time adaptation using only reliable historical information from the test stream.

We evaluate SECO on 11 datasets under the within-dataset OS-TTA protocol, where it achieves 65.01\% HOS and
82.96\% AUROC, outperforming ROSITA~\cite{2025_tmlr_rosita} and AdaND~\cite{2025_iclr_zs_ntta} by 3.34/2.50 and
9.63/10.88 HOS/AUROC points, respectively. SECO also remains highly competitive under a representative conventional
cross-dataset protocol. These results demonstrate SECO's effectiveness for task-relevant unknowns and its generalization to the conventional cross-dataset setting.

In summary, our main contributions are as follows:
\begin{itemize}
\item We study CLIP-based OS-TTA with task-relevant unknown categories under a within-dataset evaluation protocol covering 11 standard image classification datasets, and show that semantically related unknowns may receive high known-class confidence and contaminate online adaptation.
\item We propose \textbf{SECO}, which explicitly models competition between known-class explanations and semantic exits, together with selective memory correction under frozen CLIP parameters.
\item Extensive experiments show that \textbf{SECO} achieves the best average performance under the proposed within-dataset protocol and remains competitive under conventional cross-dataset protocols.
\end{itemize}

\section{Related Work}
\label{sec:Related-Work}
\textbf{Open-set Test-time Adaptation.}
Test-time adaptation (TTA) adapts pretrained models to unlabeled
target distributions by updating model statistics, parameters, or
prompts during inference~\cite{2021_ICLR_TENT,meng2025b2tpt}. Recent CLIP-based TTA methods exploit
image--text alignment and textual prototypes, but typically assume
that all test samples belong to the known label space
~\cite{2025_nips_dota,2022_nips_tpt,2025_nips_SCA}. Open-set TTA extends this
setting by adapting to distribution shifts while rejecting unknown
samples. Existing methods derive open-set decisions from entropy,
confidence partitioning, batch statistics, or historical
prototypes~\cite{2025_tmlr_rosita,2026_cvpr_doco}. However, these
decisions still rely mainly on responses within the known label
space, allowing semantically related unknowns to be absorbed into
known classes. SECO instead introduces task-relevant semantic exits
beyond the known label space and prevents unreliable samples from
contaminating online adaptation.

\textbf{Vision--language OOD Detection.}
Pretrained vision--language models enable zero-shot OOD detection
through image--text alignment without task-specific outlier data~\cite{2024_ARXIV_VLM_OOD_SURVEY}.
Existing methods either derive scores from similarity, confidence,
or energy over known-class prototypes, or improve OOD sensitivity
through prompt ensembling, score calibration, and additional textual
concepts~\cite{2022_nips_MCM,ICLR_2024_Neglabel}. Although requiring
little or no additional training, they generally make independent
predictions and remain vulnerable to unknowns strongly aligned with
known-class prompts. NegLabel, for example, complements known labels
with a negative vocabulary. In contrast, SECO uses task-relevant
semantic exits as local competitors around the known label space and
recalibrates their competition using historical visual evidence.

%% file: sections/method_v3.tex
\section{Method}
\begin{figure*}[!t]
    \centering
    \includegraphics[width=0.99\linewidth]{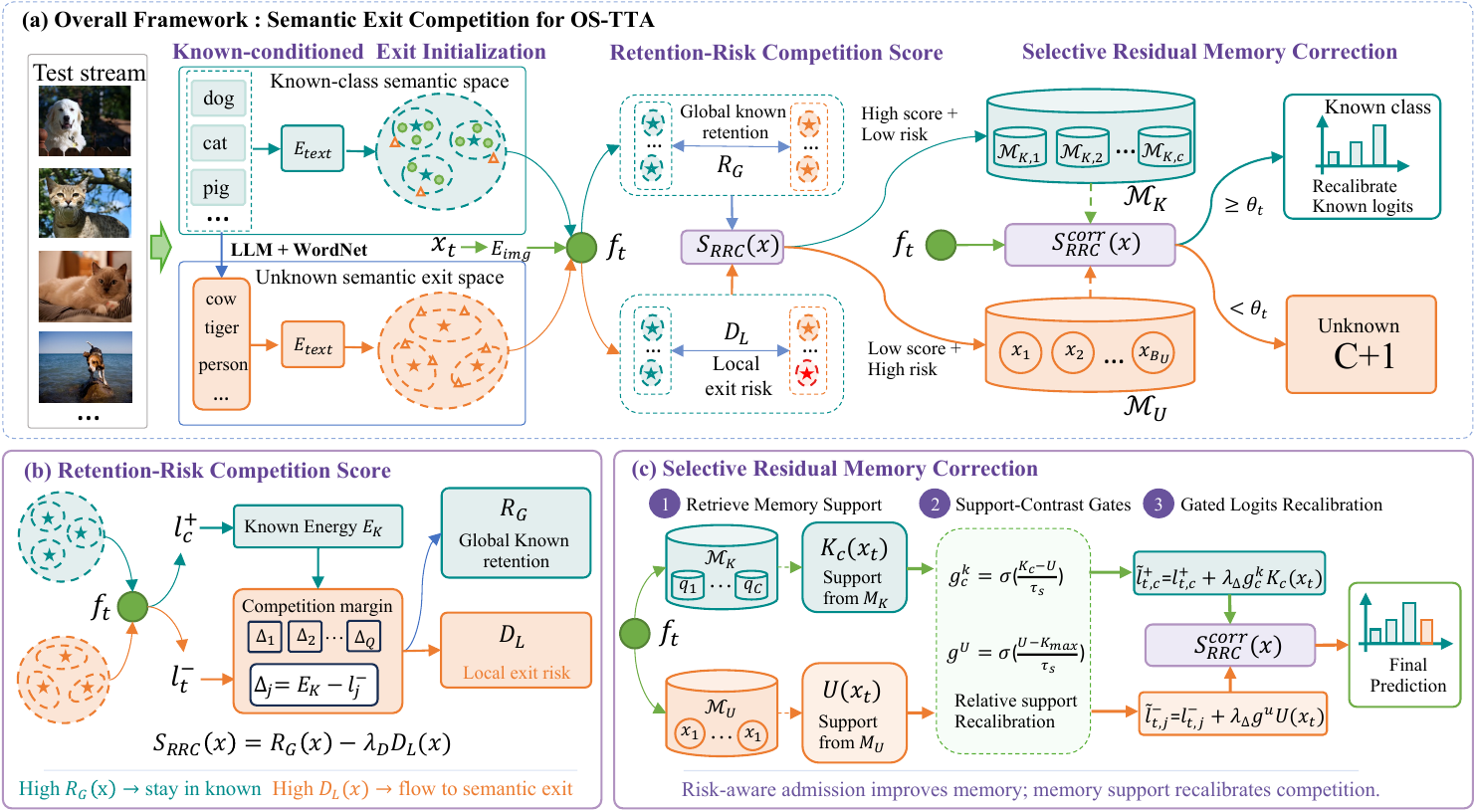}
    \caption{Overview of \textbf{SECO}. It introduces semantic exit competition through Retention--Risk Competition (RRC) and refines decisions via Selective Residual Memory Correction (RMC) for OS-TTA.}
    \label{fig:framework}
\end{figure*}

\subsection{Problem Setup and Overview}

\textbf{Problem Setup.} We study CLIP-based instance-wise online OS-TTA on an unlabeled downstream target stream. Test samples arrive sequentially as $\{x_t\}_{t=1}^{T}$. At time $t$, the model observes only the current sample $x_t$ and the state accumulated from previous samples, and must produce an immediate prediction without accessing future data. Given frozen image and text encoders $E_{\rm img}$ and $E_{\rm text}$, and a known label set $\mathcal{Y}_K=\{1,\ldots, C\}$, the goal is to classify known samples, reject unknown ones, and improve predictions using the evolving test stream.

\textbf{Overview.} As shown in Fig.~\ref{fig:framework}, \textbf{SECO} consists of two modules.
RRC compares known-class explanations with semantic exits to obtain a base open-set decision, after which RMC recalibrates the competition using reliable visual evidence from preceding test samples. Both modules use only statistics and memories available before time $t$, and the online state is updated after the final prediction. SECO therefore performs causal adaptation with frozen CLIP parameters.

\subsection{Retention--Risk Competition (RRC)}

In task-specific deployments, unknown categories semantically
close to known classes form challenging near-OOD cases that can
receive high confidence from closed-set classifiers
~\cite{2022_nips_Openood,2022_nips_MCM}.
Unknowns far from known semantics are often easier to reject,
whereas these near-OOD samples require informative competition
beyond the known label space. 
We therefore construct a semantic exit prototype set $\mathcal{N}={n_j}_{j=1}^{Q}$ using only known-class names and a fixed WordNet resource. Given the known-class list, an LLM first selects relevant WordNet~\cite{1995_wordnet} branches from a predefined inventory. Candidate terms are then ranked by their CLIP similarity to known prototypes and filtered by shared fixed rules and a constrained LLM keep/drop review. Each retained term is encoded as a normalized semantic exit prototype $n_j$. These prototypes are not intended to enumerate or identify the ground-truth unknown classes. Instead, they locally complement the known label space with task-relevant yet semantically distinct directions that can challenge misleading known-class assignments. Full construction details are in Appendix~\ref{app:dictionary}.

Let $w_c$ denote the normalized text prototype of known class
$c$. For the current sample, we compute
\begin{equation}
\begin{aligned}
f_t &= \operatorname{Normalize}(E_{\rm img}(x_t)),\\
\ell_c^{+}(x_t) &= \alpha f_t^\top w_c,\qquad
\ell_j^{-}(x_t) = \alpha f_t^\top n_j,
\end{aligned}
\end{equation}
where $\alpha$ is the CLIP logit scale. Instead of relying only
on the maximum known-class response, we aggregate evidence from
the entire known label space and compare it against each exit:
\begin{equation}
\begin{aligned}
E_K(x_t)
&=
\frac{1}{\beta}
\log\sum_{c=1}^{C}
\exp\!\left(\beta\ell_c^{+}(x_t)\right),\\
\Delta_j(x_t)
&=
E_K(x_t)-\ell_j^{-}(x_t),
\end{aligned}
\end{equation}
where $\beta$ is a temperature parameter. A large positive margin favors the known label space, whereas a small or negative margin indicates strong competition from a semantic exit.

The competition is asymmetric: reliable known acceptance should
receive broad support from the known label space, whereas a
near-OOD sample may be exposed by only a few strongly competitive
exits. Accordingly, let $\mathcal{T}_m(x_t)$ contain the $m$ exits
with the largest exit logits, and let
$\mathcal{H}_k(x_t)\subseteq\mathcal{T}_m(x_t)$ contain the $k$
exits with the smallest margins:
\begin{equation}
\begin{aligned}
R_G(x_t)
&=
\frac{1}{m}
\sum_{j\in\mathcal{T}_m(x_t)}
\sigma\!\left(\Delta_j(x_t)\right),\\
D_L(x_t)
&=
\frac{1}{k}
\sum_{j\in\mathcal{H}_k(x_t)}
\sigma\!\left(
-\frac{\Delta_j(x_t)}{\tau_D}
\right).
\end{aligned}
\end{equation}

Here, global known retention $R_G$ measures broad support from
the known label space, while local exit risk $D_L$ captures the
strongest local challenges from semantic exits. The resulting
RRC score is
\begin{equation}
S_{\rm RRC}(x_t)
=
R_G(x_t)-\lambda_D D_L(x_t),
\end{equation}
where $\lambda_D$ controls the penalty imposed by local exit risk.

A high RRC score favors known acceptance. We maintain a buffer
of historical base RRC scores, initialized with a fixed prior
value. Before observing $W=512$ samples, the threshold
$\theta_t$ is the mean of the initialization and all available
previous scores; afterward, it is the mean of the latest $W$
scores. Since the current score is inserted only after its final
prediction, it does not affect its own threshold. The initial
prediction is
\begin{equation}
\hat{y}_t^{\rm base}
=
\begin{cases}
\arg\max_c\ell_c^{+}(x_t),
& S_{\rm RRC}(x_t)\geq\theta_t,\\
C+1,
& S_{\rm RRC}(x_t)<\theta_t,
\end{cases}
\end{equation}
where $C+1$ denotes the unknown label.

\subsection{Selective Residual Memory Correction (RMC)}

RRC derives open-set evidence from image--text alignment, but
semantic exits provide only general textual directions and may
not fully capture the visual structure of the current target
stream. RMC therefore uses instance-level evidence accumulated
online to calibrate the competition between known classes and
semantic exits with target-domain visual support.

We maintain class-wise known memories
$\mathcal{M}_K=\{\mathcal{M}_{K,c}\}_{c=1}^{C}$ and an unknown
memory $\mathcal{M}_U$. Memory admission is determined by the
base RRC decision, its competition score, and local exit risk.
Let $\theta_t^K$ and $\theta_t^U$ be the mean historical RRC
scores of samples predicted as known and unknown, respectively,
and let $\mu_{D,t}$ be the historical mean of local exit risk.
These statistics use the same rolling window and fixed
initialization strategy as $\theta_t$. A sample predicted as
known is admitted into $\mathcal{M}_{K,\hat y_t^{\rm base}}$
when
\begin{equation}
S_{\rm RRC}(x_t)\geq\theta_t^K,
\qquad
D_L(x_t)\leq\mu_{D,t},
\end{equation}
whereas a sample predicted as unknown is admitted into
$\mathcal{M}_U$ when
\begin{equation}
S_{\rm RRC}(x_t)\leq\theta_t^U,
\qquad
D_L(x_t)\geq\mu_{D,t}.
\end{equation}

Known candidates must simultaneously exhibit strong known-space
retention and low exit risk, whereas unknown candidates must
exhibit the opposite pattern. This agreement-based admission
rule preserves reliable known and unknown evidence while
excluding ambiguous observations.

For the current sample, RMC retrieves visual support only from
memories constructed before time $t$:
\begin{equation}
\begin{aligned}
K_c(x_t)
&=
\operatorname{TopKSim}
\left(f_t,\mathcal{M}_{K,c}^{t-1}\right),\\
U(x_t)
&=
\operatorname{TopKSim}
\left(f_t,\mathcal{M}_{U}^{t-1}\right),\\
K_{\max}(x_t)
&=
\max_c K_c(x_t).
\end{aligned}
\end{equation}

Here, $\operatorname{TopKSim}$ averages cosine similarities over up to the top-$K_r$ features in the pre-$t$ memory, returning zero if the memory is empty.

Directly adding memory evidence may introduce unreliable
corrections. We therefore contrast the support from the two
memories through
\begin{equation}
\begin{aligned}
g_c^K(x_t)
&=
\sigma\!\left(
\frac{K_c(x_t)-U(x_t)}{\tau_s}
\right),\\
g^U(x_t)
&=
\sigma\!\left(
\frac{U(x_t)-K_{\max}(x_t)}{\tau_s}
\right),
\end{aligned}
\end{equation}
where $\tau_s$ controls the gate sensitivity. The gated
supports are added as residual corrections:
\begin{equation}
\begin{aligned}
\ell_{c,\mathrm{corr}}^{+}(x_t)
&=
\ell_c^{+}(x_t)
+\lambda_{\Delta}g_c^K(x_t)K_c(x_t),\\
\ell_{j,\mathrm{corr}}^{-}(x_t)
&=
\ell_j^{-}(x_t)
+\lambda_{\Delta}g^U(x_t)U(x_t).
\end{aligned}
\end{equation}

The known correction is class-specific, whereas the unknown correction is shared across exits. We recompute the RRC score from the corrected logits, apply the same threshold $\theta_t$, and classify retained samples using the corrected known logits. After prediction, the historical statistics are updated with the base RRC score and local risk, and qualified samples are inserted into the corresponding memories. Each known-class memory and the unknown memory are capped at $B_K$ and $B_U$, respectively, with FIFO replacement upon reaching capacity.

\input{tabs/main_result01}

\input{tabs/ID_ood}

\input{tabs/main_res02}

%% file: tabs/main_result01.tex
\begin{table*}[t]
  \centering
  \renewcommand{\arraystretch}{1.0}
  \scalebox{0.79}{
    \begin{tabular}{
    >{\centering\arraybackslash}p{2.9cm}
    >{\centering\arraybackslash}p{1.15cm}
    >{\centering\arraybackslash}p{1.15cm}
    >{\centering\arraybackslash}p{1.15cm}
    >{\centering\arraybackslash}p{1.15cm}
    >{\centering\arraybackslash}p{1.15cm}
    >{\centering\arraybackslash}p{1.15cm}
    >{\centering\arraybackslash}p{1.15cm}
    >{\centering\arraybackslash}p{1.15cm}
    >{\centering\arraybackslash}p{1.15cm}
    >{\centering\arraybackslash}p{1.15cm}
    >{\centering\arraybackslash}p{1.15cm}
    >{\centering\arraybackslash}p{1.15cm}
    }

    \toprule
    \multirow{2}[2]{*}{\textbf{Method}} & \multicolumn{2}{c}{\textbf{ImageNet}} & \multicolumn{2}{c}{\textbf{Aircraft}} & \multicolumn{2}{c}{\textbf{Caltech101}} & \multicolumn{2}{c}{\textbf{Cars}} & \multicolumn{2}{c}{\textbf{DTD}} & \multicolumn{2}{c}{\textbf{EuroSAT}} \\
    \cmidrule(lr){2-3}
    \cmidrule(lr){4-5}
    \cmidrule(lr){6-7}
    \cmidrule(lr){8-9}
    \cmidrule(lr){10-11}
    \cmidrule(lr){12-13}
    
    & \textbf{HOS}   & \textbf{AUROC}   & \textbf{HOS}   & \textbf{AUROC}   & \textbf{HOS}   & \textbf{AUROC}   & \textbf{HOS}   & \textbf{AUROC}   & \textbf{HOS}   & \textbf{AUROC}   & \textbf{HOS}   & \textbf{AUROC} \\
    \midrule
    MCM   & 61.01  & 73.38  & 26.52  & 39.51  & 81.97  & 88.06  & 53.22  & 63.53  & 52.89  & 68.51  & 52.97  & 79.79  \\
    MaxLogit & 58.58  & 75.72  & 27.89  & 54.69  & 69.35  & 83.47  & 64.67  & 91.10  & 48.06  & 66.33  & 58.92  & 86.04  \\
    Energy & 56.59  & 74.14  & 24.43  & 57.01  & 68.39  & 81.39  & 63.56  & 91.03  & 45.98  & 63.89  & 58.04  & 85.64  \\
    NegLabel & 57.78  & 76.83  & 18.68  & 56.37  & 77.56  & 85.56  & 43.91  & 88.34  & 42.49  & 63.64  & 47.12  & 69.88  \\
    NegRefine & 54.51  & \textbf{77.86}  & 19.01  & 55.13  & 79.65  & 89.65  & 41.25  & 89.26  & 46.20  & 63.63  & 51.59  & 72.43  \\
    DOTA  & 53.56  & 64.19  & 27.68  & 37.69  & 73.76  & 86.02  & 49.38  & 54.77  & \textbf{55.51 } & 66.82  & 43.44  & 61.22  \\
    TPT   & 51.40  & 71.62  & 27.18  & 40.72  & 74.90  & 85.62  & 55.04  & 67.49  & 47.75  & 70.61  & 34.65  & 55.67  \\
    O-TPT & 52.52  & 73.59  & 23.71  & 39.36  & 79.96  & 87.40  & 52.98  & 63.86  & 47.21  & 68.02  & 40.14  & 67.07  \\
    UniEnt-CLIP & 5.70  & 50.04  & 23.89  & 39.70  & 81.32  & 85.14  & 40.99  & 63.73  & 53.18  & 67.71  & 55.93  & 81.41  \\
    ROSITA & 59.48  & 75.46  & \textbf{28.49 } & 54.46  & 70.65  & 83.31  & 67.88  & 91.11  & 47.93  & 66.26  & \textbf{60.42}  & \textbf{91.90 } \\
    DOCO-CLIP & 60.11  & 75.93  & 24.04  & 59.60  & 69.64  & 82.75  & 67.28  & 90.80  & 48.00  & 66.66  & 27.41  & 65.03  \\
    AdaND & 54.04  & 68.28  & 26.14  & 39.20  & 74.49  & 87.16  & 47.51  & 61.65  & 51.06  & 67.48  & 51.29  & 77.32  \\
    
    \hdashline
    
       \textbf{RRC-only} & 60.48  & 76.29  & 26.58  & 60.89  & 85.38  & 92.47  & 66.36  & 89.52  & 49.28  & 69.14  & 58.44  & 86.24  \\
    \textbf{SECO} & \textbf{61.47 } & 77.09 & 27.11  & \textbf{61.50 } & \textbf{85.87 } & \textbf{92.81 } & \textbf{68.28 } & \textbf{91.24 } & 51.60  & \textbf{70.75 } & 58.60  & 87.21  \\

    \midrule
    \midrule
    
    \multirow{2}[2]{*}{\textbf{Method}} & \multicolumn{2}{c}{\textbf{Flower102}} & \multicolumn{2}{c}{\textbf{Food101}} & \multicolumn{2}{c}{\textbf{Pets}} & \multicolumn{2}{c}{\textbf{SUN397}} & \multicolumn{2}{c}{\textbf{UCF101}} & \multicolumn{2}{c}{\textbf{AVG.}} \\
    \cmidrule(lr){2-3}
    \cmidrule(lr){4-5}
    \cmidrule(lr){6-7}
    \cmidrule(lr){8-9}
    \cmidrule(lr){10-11}
    \cmidrule(lr){12-13}
    
    & \textbf{HOS}   & \textbf{AUROC}   & \textbf{HOS}   & \textbf{AUROC}   & \textbf{HOS}   & \textbf{AUROC}   & \textbf{HOS}   & \textbf{AUROC}   & \textbf{HOS}   & \textbf{AUROC}   & \textbf{HOS}   & \textbf{AUROC} \\
    \midrule
    MCM   & 67.93  & 79.20  & 75.26  & 84.37  & 73.51  & 82.03  & 59.50  & 72.44  & 65.84  & 82.31  & 60.97  & 73.92  \\
    MaxLogit & 71.16  & 85.12  & 75.35  & 89.97  & 74.59  & 88.15  & 58.38  & 76.00  & 60.36  & 81.03  & 60.66  & 79.78  \\
    Energy & 69.41  & 84.40  & 73.82  & 89.39  & 73.27  & 87.11  & 56.53  & 74.49  & 57.15  & 77.70  & 58.83  & 78.74  \\
    NegLabel & 69.25  & 85.11  & 70.71  & 89.29  & 64.96  & 87.06  & 52.48  & 72.46  & 53.43  & 74.73  & 54.40  & 77.21  \\
    NegRefine & 65.64  & 81.95  & 67.26  & 89.86  & 63.23  & 87.53  & 49.00  & 73.47  & 54.26  & 76.04  & 53.78  & 77.89  \\
    DOTA  & 67.68  & 76.77  & 68.92  & 81.06  & 61.84  & 76.09  & 52.92  & 64.42  & 61.51  & 74.95  & 56.02  & 67.64  \\
    TPT   & 68.55  & 81.85  & 54.99  & 83.09  & 58.80  & 80.82  & 52.45  & 70.93  & 59.48  & 83.85  & 53.20  & 72.02  \\
    O-TPT & 68.09  & 80.31  & 75.29  & 84.74  & 67.46  & 76.64  & 56.44  & 72.88  & 63.71  & 84.19  & 57.05  & 72.55  \\
    UniEnt-CLIP & 56.26  & 71.07  & 13.54  & 50.50  & 65.09  & 76.57  & 13.29  & 53.70  & 66.08  & 83.51  & 43.21  & 65.73  \\
    ROSITA & 71.09  & \textbf{85.56 } & 73.19  & 89.38  & \textbf{78.23 } & \textbf{89.55 } & 59.19  & 76.75  & 61.80  & 81.37  & 61.67  & 80.46  \\
    DOCO-CLIP & \textbf{71.94 } & 84.96  & 75.72  & 89.62  & 76.56  & 88.04  & 58.45  & 75.90  & 62.20  & 81.08  & 58.30  & 78.22  \\
    AdaND & 67.22  & 78.04  & 61.28  & 81.59  & 54.55  & 78.74  & 54.82  & 71.30  & 66.77  & 82.11  & 55.38  & 72.08  \\
    
    \hdashline
    
    \textbf{RRC-only} & 67.57  & 80.20  & 78.20  & 88.68  & 77.32  & 88.17  & 62.69  & 79.61  & 69.47  & 88.95  & 63.80  & 81.83  \\
    \textbf{SECO} & 68.80  & 80.52  & \textbf{80.70 } & \textbf{91.70 } & 78.12  & 88.67  & \textbf{63.45 } & \textbf{80.54 } & \textbf{71.16 } & \textbf{90.55 } & \textbf{65.01 } & \textbf{82.96 } \\

    \bottomrule
    \end{tabular}}
    \caption{Comparison of open-set test-time adaptation performance across 11 datasets. SECO includes both RRC and RMC.}
  \label{tab:main_results}
\end{table*}

%% file: tabs/ID_ood.tex
\newcommand{\best}[1]{\multicolumn{1}{c}{\textbf{#1}}}

\begin{table}[!t]
  \centering
  \setlength{\tabcolsep}{0pt}
  \renewcommand{\arraystretch}{1.1}

  \scalebox{0.83}{\begin{tabular}{
    @{}l@{\hspace{9pt}}
    S[table-format=3.1]@{\hspace{3pt}}
    S[table-format=3.1]@{\hspace{8pt}}
    S[table-format=3.1]@{\hspace{3pt}}
    S[table-format=3.1]@{\hspace{8pt}}
    S[table-format=3.1]@{\hspace{3pt}}
    S[table-format=3.1]@{\hspace{8pt}}
    S[table-format=3.1]@{\hspace{3pt}}
    S[table-format=3.1]
    @{}
  }
  \toprule
  \textbf{Method}
    & \multicolumn{2}{c}{\textbf{iNaturalist}}
    & \multicolumn{2}{c}{\textbf{Texture}}
    & \multicolumn{2}{c}{\textbf{Places}}
    & \multicolumn{2}{c}{\textbf{SUN}} \\
  \midrule

  MCM
    & 80.3 & 93.6
    & 83.5 & 96.5
    & 79.0 & 92.3
    & 79.7 & 92.7 \\

  MaxLogit
    & 88.9 & 99.9
    & 88.1 & 99.6
    & 88.6 & 99.8
    & 88.6 & 99.8 \\

  Energy
    & 88.6 & 99.9
    & 87.6 & 99.4
    & 88.5 & 99.8
    & 88.4 & 99.8 \\

  NegLabel
    & 91.8 & \best{100.0}
    & \best{91.6} & 99.9
    & \best{91.2} & \best{99.9}
    & \best{91.6} & 99.9 \\

  NegRefine
    & 91.7 & \best{100.0}
    & 89.7 & 99.9
    & 88.1 & \best{99.9}
    & 89.4 & 99.9 \\

  DOTA
    & 75.0 & 92.0
    & 77.8 & 93.5
    & 71.3 & 87.6
    & 71.7 & 87.0 \\

  UniEnt-CLIP
    & 91.8 & 99.9
    & 91.2 & 99.8
    & 89.8 & 99.8
    & 90.0 & 99.8 \\

  ROSITA
    & 88.6 & 99.8
    & 87.3 & 99.2
    & 88.4 & 99.7
    & 88.5 & 99.7 \\

  DOCO-CLIP
    & 88.3 & 99.7
    & 87.5 & 99.3
    & 88.2 & 99.6
    & 87.7 & 99.4 \\

  AdaND
    & \best{91.9} & 99.7
    & \best{91.9} & 99.8
    & 90.9 & 99.4
    & \best{91.6} & 99.5 \\

  \hdashline

  \textbf{RRC-only}
    & 89.0 & \best{100.0}
    & 88.2 & 99.9
    & 86.4 & 99.8
    & 86.5 & 99.9 \\

  \textbf{SECO}
    & 90.7 & \best{100.0}
    & 90.6 & \best{100.0}
    & 90.5 & \best{99.9}
    & 90.2 & \best{100.0} \\

  \bottomrule
  \end{tabular}}

  \caption{
    Cross-dataset open-set performance on Oxford-Pets (ID).
Columns report HOS/AUROC (\%).
  }
  \label{tab:id_ood}
\end{table}

%% file: tabs/main_res02.tex
\begin{table}[!t]
  \centering
    \renewcommand{\arraystretch}{1.1}
    \noindent
    \resizebox{\linewidth}{!}{\begin{tabular}{
    >{\centering\arraybackslash}p{2.2cm}
    >{\centering\arraybackslash}p{0.95cm}
    >{\centering\arraybackslash}p{0.95cm}
    >{\centering\arraybackslash}p{0.95cm}
    >{\centering\arraybackslash}p{0.95cm}
    >{\centering\arraybackslash}p{0.95cm}
    >{\centering\arraybackslash}p{0.95cm}
    }
    \toprule
    \multirow{2}[2]{*}{\textbf{Method}} & \multicolumn{2}{c}{\textbf{Normal}} & \multicolumn{2}{c}{\textbf{Near}} & \multicolumn{2}{c}{\textbf{Far}} \\
    \cmidrule(lr){2-3} 
    \cmidrule(lr){4-5}
    \cmidrule(lr){6-7}
    
    & \textbf{HOS}   & \textbf{AUROC}   & \textbf{HOS}   & \textbf{AUROC}   & \textbf{HOS}   & \textbf{AUROC} \\
    \cmidrule{1-7} 
    MCM   & 60.97  & 73.92  & 60.11  & 70.81  & 58.18  & 71.21  \\
    MaxLogit & 60.66  & 79.78  & 60.87  & 72.17  & 56.24  & 77.90  \\
    Energy & 58.83  & 78.74  & 58.25  & 74.55  & 58.02  & 78.70  \\
    NegLabel & 54.40  & 77.21  & 52.94  & 72.80  & 54.45  & 79.64  \\
    NegRefine & 53.78  & 77.89  & 51.74 & 71.85  & 54.30  & 80.21  \\
    DOTA  & 56.02  & 67.64  & 53.83  & 68.57  & 54.68  & 66.55  \\
    TPT   & 53.20  & 72.02  & 52.86  & 69.45  & 52.53  & 69.12  \\
    O-TPT & 57.05  & 72.55  & 53.93  & 72.54  & 53.67  & 72.47  \\
    UniEnt-CLIP & 43.21  & 65.73  & 44.86  & 63.90  & 50.70  & 69.10  \\
    ROSITA & 61.67  & 80.46  & 59.77  & 76.16  & 58.74  & 79.65  \\
    DOCO-CLIP & 58.30  & 78.22  & 57.82  & 74.67  & 54.40  & 78.85  \\
    AdaND & 55.38 	& 72.08 & 	48.05 & 	68.07 &  	53.05 & 	69.75 \\
    
    \hdashline
    \textbf{RRC-only} & 63.80  & 81.83  & 61.14  & 76.29  & 60.30  & 80.49  \\
    \textbf{SECO} & \textbf{65.01 } & \textbf{82.96 } & \textbf{62.05 } & \textbf{76.91 } & \textbf{61.26 } & \textbf{80.79 } \\
    \bottomrule
    \end{tabular}}\caption{Average performance under different OOD split settings. }
  \label{tab:split_results}
\end{table}

%% file: sections/experiments.tex
\section{Experiments}
\label{sec:Experiments}

\subsection{Experimental Settings}
\paragraph{Datasets.}
Following prior CLIP-based test-time adaptation work, our
within-dataset evaluation uses 11 benchmarks:
ImageNet~\cite{2009_CVPR_IMAGENET},
Flowers102~\cite{2008_FLOWER102},
DTD~\cite{2014_CVPR_DTD},
OxfordPets~\cite{2012_CVPR_PETS},
StanfordCars~\cite{2013_ICCV_CARS},
UCF101~\cite{2012_ARXIV_UCF101},
Caltech101~\cite{2004_CVPRW_CALTECH},
Food101~\cite{2014_ECCV_FOOD101},
SUN397~\cite{2010_SUN397},
Aircraft~\cite{2013_arxiv_fgvc}, and
EuroSAT~\cite{2019_JSTAR_EUROSAT}.
We hold out approximately 25\% of each benchmark's classes
as unknown. Following prior OSDA partitioning
strategies~\cite{li2026beyond}, the default split uses
lexicographic class-name ordering, while Near and Far control
known--unknown semantic relatedness using CLIP text
embeddings. For cross-dataset evaluation, we follow
AdaND~\cite{2025_iclr_zs_ntta}, using OxfordPets as ID and
iNaturalist~\cite{2018_CVPR_INATURALIST_DATASET}, Texture,
Places~\cite{2017_TPAMI_PLACE_DATASET}, and SUN as OOD at a
1:1 ID/OOD ratio. Details are provided in
Appendix~\ref{appendix:Experimental Settings}.

\paragraph{Baselines.}
We compare SECO with CLIP-based OOD detectors
(MCM~\cite{2022_nips_MCM}, MaxLogit~\cite{2022_PMLR_max_logits_ood},
Energy~\cite{2020_nips_energy},
NegLabel~\cite{ICLR_2024_Neglabel}, and
NegRefine~\cite{iccv_2025_negrefine}),
CLIP-TTA methods
(DOTA~\cite{2025_nips_dota},
TPT~\cite{2022_nips_tpt}, and
O-TPT~\cite{2025_cvpr_o_tpt}),
and OS-TTA methods
(UniEnt~\cite{2024_cvpr_UniEnt},
ROSITA~\cite{2025_tmlr_rosita},
DOCO~\cite{2026_cvpr_doco}, and
AdaND~\cite{2025_iclr_zs_ntta}).
TTA methods without native rejection use MCM.
All methods share the same CLIP backbone, prompt templates,
and three shuffled test streams.
We retain the native online decision rules of OS-TTA methods.
For score-based methods without one, we use a shared causal
running-mean threshold, computed from a fixed prior and
preceding scores during warm-up and from the latest 512 scores
thereafter; the current sample is added only after prediction.
We report mean HOS and AUROC, where HOS is the harmonic mean of known-class accuracy and unknown-rejection accuracy, and AUROC is a threshold-independent measure of known–unknown separability.

\paragraph{Implementation Details.}
We use pretrained CLIP ViT-B/16 as the default backbone and keep all model parameters frozen throughout testing. Unless otherwise stated, we use a single set of hyperparameters across all datasets, open-set splits, and stream orders, without dataset-specific tuning. Specifically, we set $m=32$, $k=8$, $\lambda_D=0.15$, $\lambda_{\Delta}=0.05$, $B_K=128$, $B_U=4096$, and $K_r=16$. Additional implementation details are provided in Appendix~\ref{appendix:Experimental Settings}.

\input{tabs/rrc_ablation}

\subsection{Main Results and Robustness}

\paragraph{Overall and Cross-protocol Performance.}

On the 11 within-dataset benchmarks
(Table~\ref{tab:main_results}), SECO achieves the best average performance of $65.01\%$ HOS and $82.96\%$ AUROC,
surpassing ROSITA by $3.34/2.50$ points and DOCO-CLIP by $6.71/4.74$ points. RMC improves RRC on all datasets, with
average gains of $1.21/1.13$ points. 
Under the conventional cross-dataset protocol
(Table~\ref{tab:id_ood}), performance improves markedly
for nearly all methods, suggesting that external OOD samples
are easier to reject than task-relevant unknowns drawn from
the same dataset. SECO remains competitive across all four
external OOD sources, achieving $90.2$--$90.7\%$ HOS and
$99.9$--$100.0\%$ AUROC.

\paragraph{Robustness to Different OOD Splits.}
We evaluate SECO under Normal, Near, and Far splits. Near and Far select unknown classes with high and low CLIP text
similarity to known classes, respectively, while Normal uses the default split. As shown in Table~\ref{tab:split_results},
SECO achieves the best HOS and AUROC under all three settings. Notably, RRC already performs best on the Near split, where
unknown classes are more semantically related to known ones, and RMC further improves both metrics. These results demonstrate
the robustness of semantic exit competition to different known--unknown semantic relationships.

\begin{figure}[!t]
    \centering
    \vspace{-2mm}

    \begin{subfigure}[b]{0.23\textwidth}
        \centering
        \includegraphics[width=\linewidth]{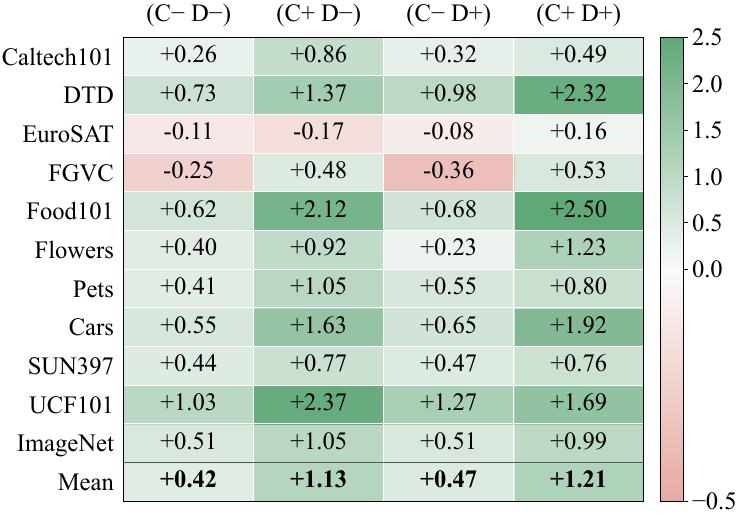}
        \caption{HOS gain (Percentage points)}
        \label{fig:rmc_hos}
    \end{subfigure}
    \begin{subfigure}[b]{0.23\textwidth}
        \centering
        \includegraphics[width=\linewidth]{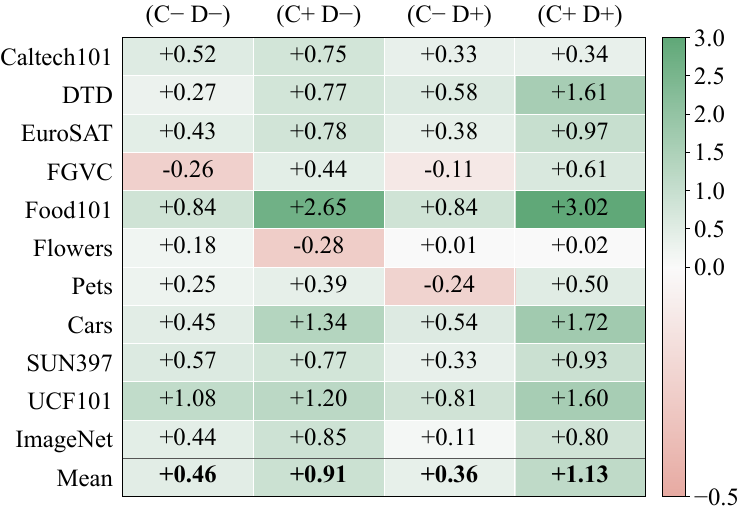}
        \caption{AUROC gain (Percentage points)}
        \label{fig:rmc_auc}
    \end{subfigure}
    \caption{Ablation of RMC components. We report the HOS and AUROC gains of four RMC variants over the RRC-only baseline across 11 datasets. \(C\) denotes the support-contrast gates, and \(D\) denotes danger-aware memory filtering during memory admission.}
    \label{fig:rmc_ablation}

    \vspace{-2mm}
\end{figure}

\input{tabs/mask_outlet}

\input{tabs/dictionay_remove}

\begin{figure*}[!t]
    \centering
    \vspace{-2mm}

    \begin{subfigure}[b]{0.158\textwidth}
        \centering
        \includegraphics[width=\linewidth]{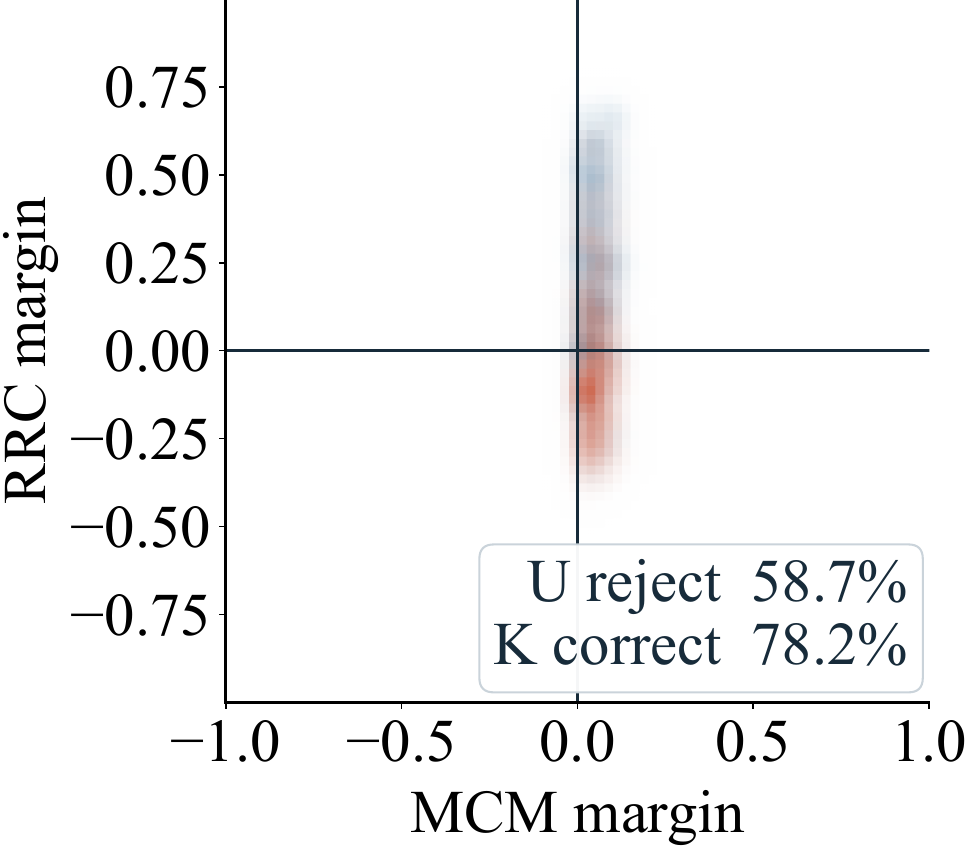}
        \caption{Low Known Conf. \\ RRC}
        \label{fig:tsne_1}
    \end{subfigure}
    \hfill
    \begin{subfigure}[b]{0.158\textwidth}
        \centering
        \includegraphics[width=\linewidth]{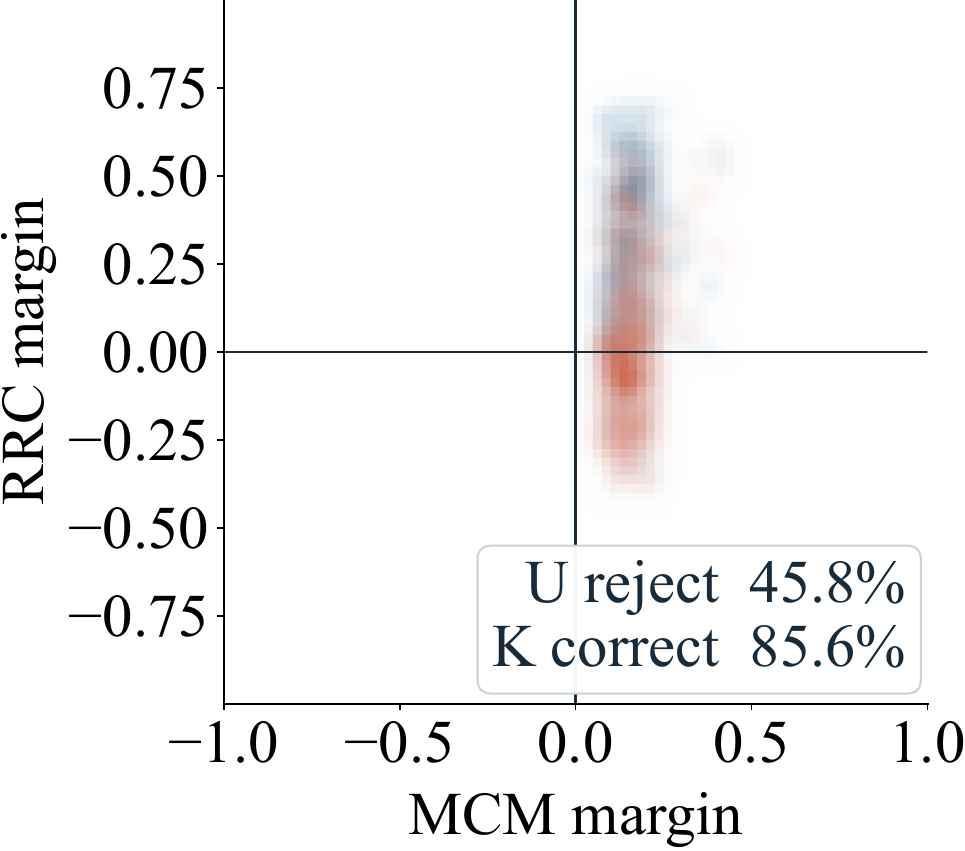}
        \caption{Medium Known Conf. \\ RRC}
        \label{fig:tsne_3}
    \end{subfigure}
    \hfill
    \begin{subfigure}[b]{0.158\textwidth}
        \centering
        \includegraphics[width=\linewidth]{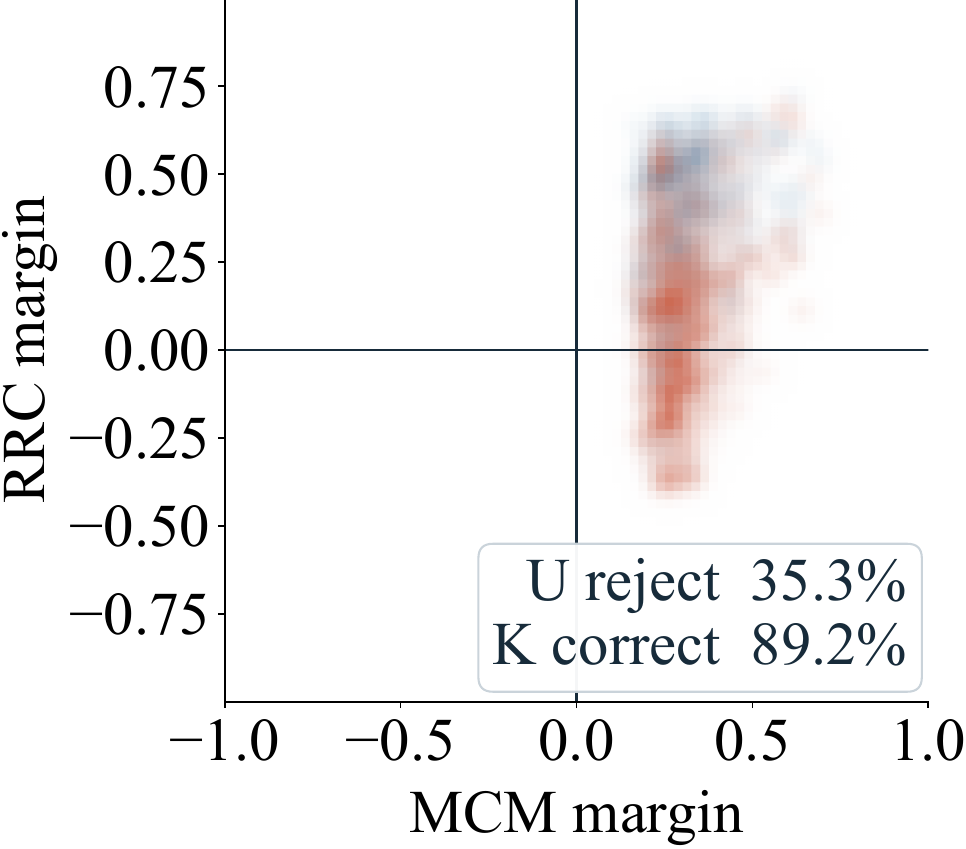}
        \caption{High Known Conf. \\ RRC}
        \label{fig:tsne_4}
    \end{subfigure}
    \hfill
    \begin{subfigure}[b]{0.158\textwidth}
        \centering
        \includegraphics[width=\linewidth]{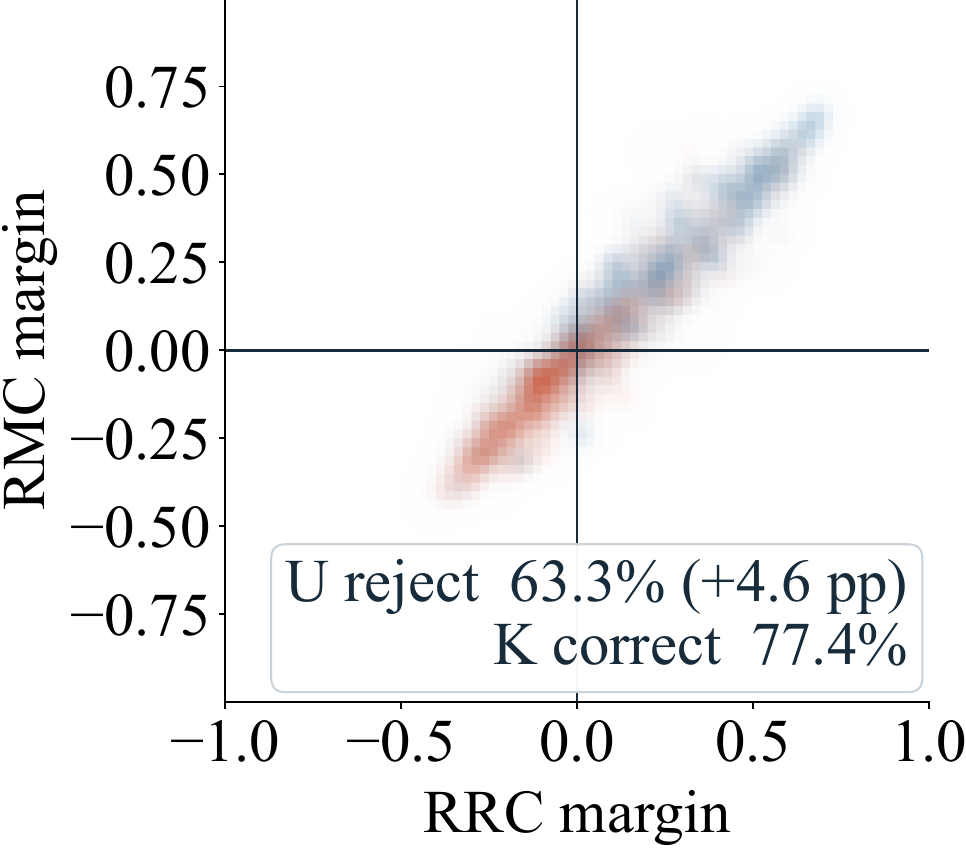}
        \caption{Low Known Conf. \\ RMC}
        \label{fig:tsne_6}
    \end{subfigure}
    \hfill
    \begin{subfigure}[b]{0.158\textwidth}
        \centering
        \includegraphics[width=\linewidth]{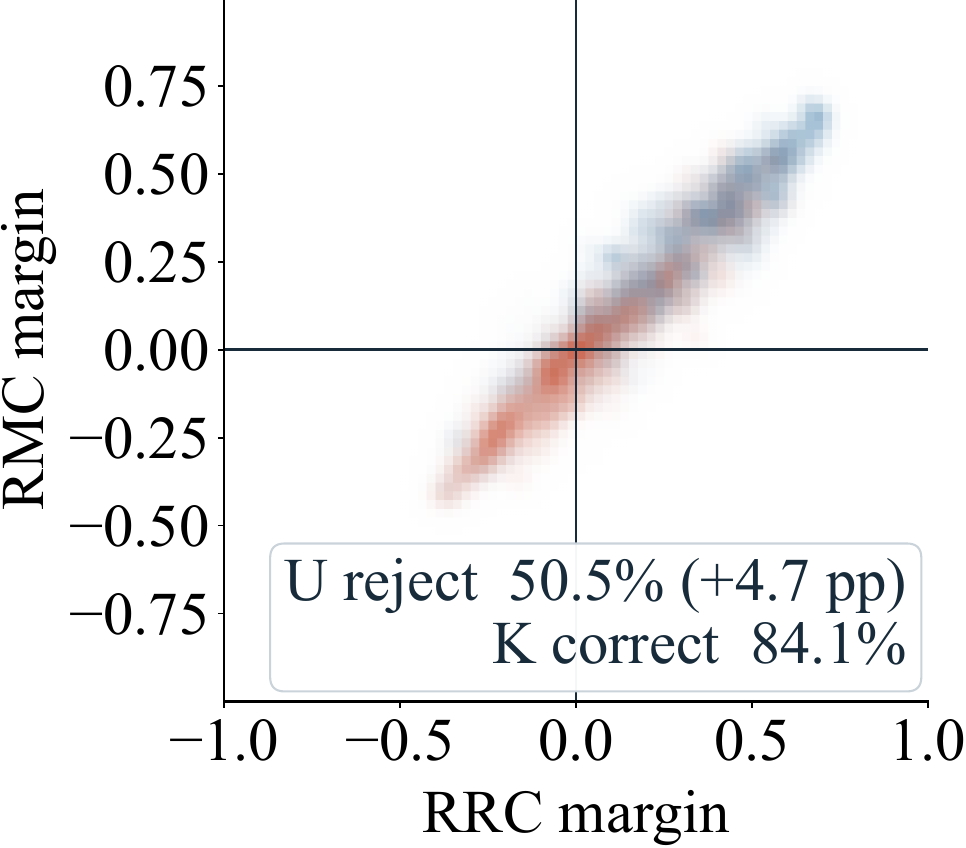}
        \caption{Medium Known Conf. \\ RMC}
        \label{fig:tsne_7}
    \end{subfigure}
    \hfill
    \begin{subfigure}[b]{0.158\textwidth}
        \centering
        \includegraphics[width=\linewidth]{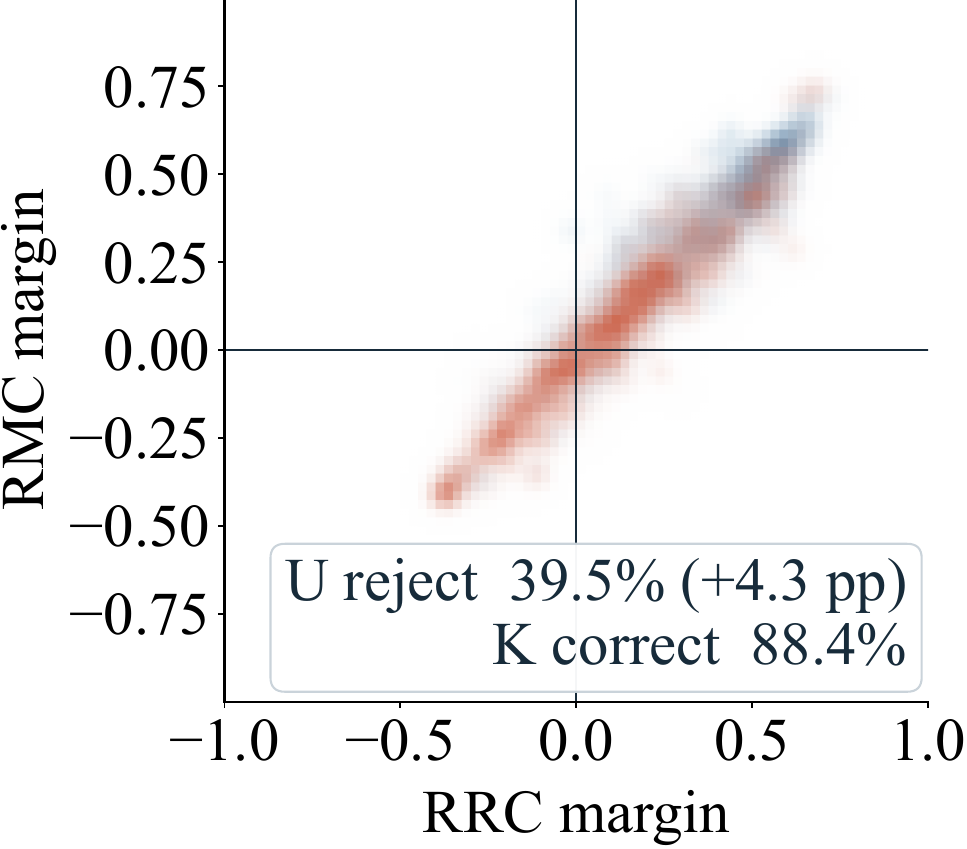}
        \caption{High Known Conf. \\ RMC}
        \label{fig:tsne_8}
    \end{subfigure}

\caption{Stage-wise recovery of MCM failures.
Hard unknowns and matched known controls are grouped by
confidence. Panels (a)--(c) show RRC versus MCM; panels
(d)--(f), RMC versus RRC. Positive margins indicate known
acceptance.}
    \label{fig:case_study}

    \vspace{-2mm}
\end{figure*}

\subsection{Ablation Study}

\paragraph{Ablation of Retention--Risk Competition.}
Table~\ref{tab:rrc_ablation} evaluates the two components of
RRC. Global Retention alone maintains competitive AUROC but
yields low HOS, indicating that broad known-space support is
insufficient for reliable open-set decisions. Local Risk
provides the main HOS improvement by capturing attraction to
dangerous exits. Combining both components achieves the best
performance, confirming that global retention provides
complementary evidence to local unknown risk.

\begin{figure}[!t]
    \centering
    \includegraphics[width=0.99\linewidth]{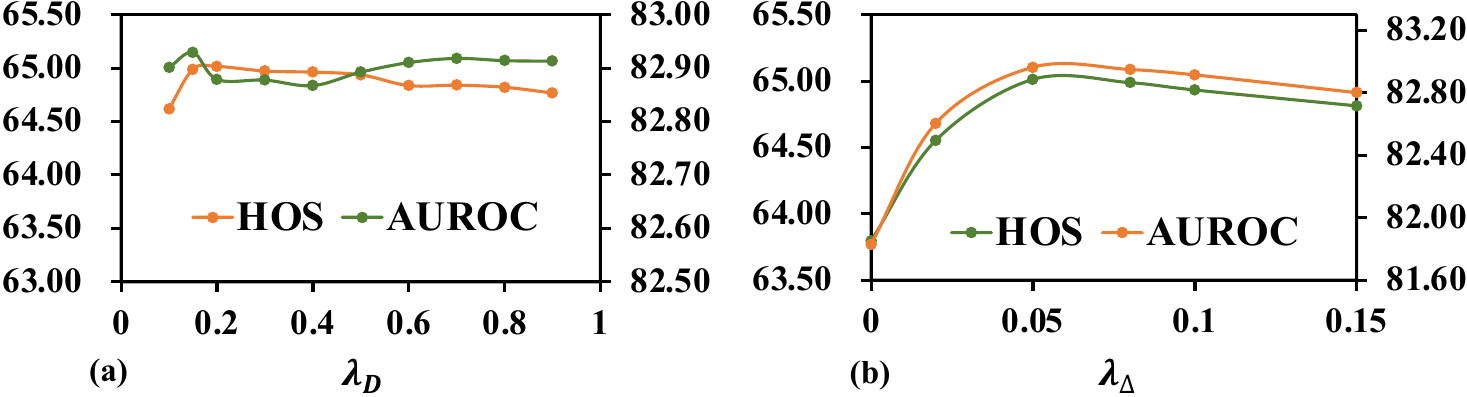}
    \caption{Sensitivity analysis of \(\lambda_D\) and \(\lambda_\Delta\). Results are averaged over 11 benchmarks.}
    \label{fig:hyper}
\end{figure}

\paragraph{Ablation of RMC Components.}
Fig.~\ref{fig:rmc_ablation} reports the gains over the RRC-only baseline when enabling the support-contrast gates ($C$) and danger-aware memory filtering ($D$). Memory correction without either component already improves the average HOS/AUROC by $0.42/0.46$ points. The gates provide a larger individual gain than memory filtering, while combining both achieves the best average gains of $1.21/1.13$ points
and improves both metrics across all 11 datasets. This shows that $C$ enables reliable use of memory support, whereas $D$ provides complementary control over memory quality.

\paragraph{Unknown-label Leakage Audit.}
Using hidden unknown labels only for post-hoc evaluation, we
remove exits that either match an unknown class name or share
its WordNet synset. As shown in
Table~\ref{tab:semantic_overlap}, performance remains nearly
unchanged, indicating that the gains do not arise from
accidental overlap with hidden unknown labels.

\paragraph{Counterfactual Verification of Semantic Exits.}
For unknown samples falsely accepted by MCM, we mask their sample-specific Top-8 exits while keeping the RRC boundary
fixed. As shown in Table~\ref{tab:outlet_counterfactual}, targeted masking substantially reduces unknown recovery and
HOS, while AUROC changes little because global retention remains intact; random masking has negligible effect. This
shows that relevant semantic exits are critical for correcting absorbed unknowns near the decision boundary.

\paragraph{Dictionary and Scoring Analysis.}
Table~\ref{tab:dictionary_score} cross-evaluates three scoring
rules with three semantic dictionaries. RRC performs best
under every dictionary, showing its advantage is not tied to
our exit construction. Our known-conditioned dictionary
further improves NegLabel and RRC scoring, with their
combination achieving the best performance.

\paragraph{Hyperparameter Analysis.}
Fig.~\ref{fig:hyper} studies the risk weight $\lambda_D$
and residual correction strength $\lambda_\Delta$. SECO is
stable over a broad range of $\lambda_D$, while a moderate
$\lambda_\Delta$ performs better than either weak or excessive
memory correction. We use $\lambda_D=0.15$ and
$\lambda_\Delta=0.05$, which provide a favorable balance
between HOS and AUROC.

\input{tabs/comparsion_with_neglabel}

\begin{figure}[!t]
    \centering
    \includegraphics[width=0.8\linewidth]{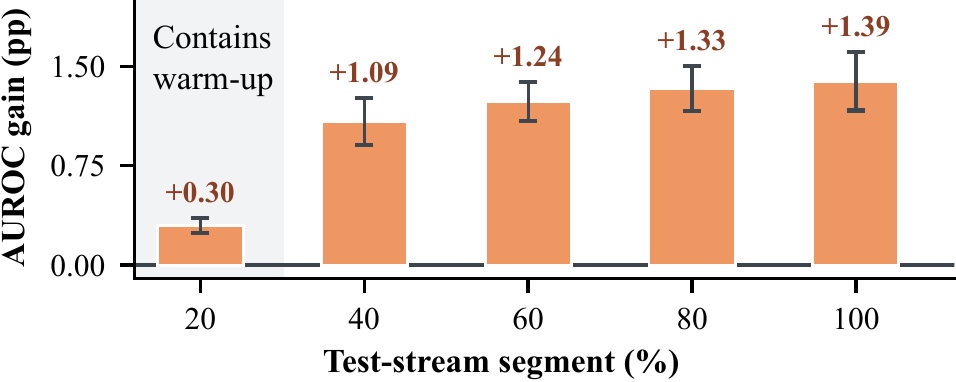}
\caption{Online evolution of memory correction. Each test stream is divided into five consecutive, non-overlapping segments. Bars report the mean segment-wise AUROC gain of RMC over RRC across 11 datasets and three randomized stream orders; error bars denote standard deviation.}
\label{fig:online_evolution}
\end{figure}

\paragraph{Online Evolution Analysis.}
To examine how RMC benefits from accumulated historical
evidence, we divide each test stream into five consecutive,
non-overlapping segments and compute the segment-wise AUROC
gain over RRC. As shown in
Fig.~\ref{fig:online_evolution}, the gain increases from
$0.30$ points in the first segment to $1.09$ points in the
second, and remains above $1.2$ points thereafter. This trend
shows that RMC becomes more effective as reliable memory
evidence accumulates and provides stable improvements during
the subsequent stream.

\paragraph{Stage-wise Recovery Analysis.}
We analyze hard unknowns accepted by MCM, group them by MCM
margin, and pair each with a known sample of similar margin.
As shown in Fig.~\ref{fig:case_study}, RRC recovers $58.7\%$,
$45.8\%$, and $35.3\%$ of hard unknowns in the low-, medium-,
and high-confidence groups, while retaining $78.2\%$, $85.6\%$,
and $89.2\%$ of matched known controls. RMC further improves
recovery by $4.6$, $4.7$, and $4.3$ pp, with retention drops
of only $0.8$, $1.5$, and $0.8$ pp. This trade-off shows that
RMC corrects hard unknowns rather than uniformly shifting
samples toward rejection.

\section {Conclusion}
This work studies a CLIP-based open-set test-time adaptation (OS-TTA) setting not fully covered by conventional cross-dataset protocols: unknown classes arise in the same task domain and are visually or semantically related to known classes. We find that such samples can strongly align with known-class text prototypes, receive high known-class confidence, and be mistakenly used as reliable evidence for updating memories, prototypes, or prompts, thereby reinforcing erroneous mappings and disrupting subsequent adaptation. To address this issue, we propose Semantic Exit Competition (SECO). Its Retention-Risk Competition module introduces potential unknown semantic exits and combines global known-space support with local attraction risk for open-set decisions. Its Selective Residual Memory Correction module accumulates reliable known and unknown visual evidence and uses only previously observed test samples to recalibrate current predictions and limit error propagation. SECO achieves the best average performance on 11 within-dataset benchmarks, remains robust across semantic splits, and is competitive under conventional cross-dataset evaluation.

%% file: tabs/rrc_ablation.tex
\begin{table}[t]
  \centering
    \renewcommand{\arraystretch}{1}
    \scalebox{0.8}{
    \begin{tabular}{
    >{\centering\arraybackslash}p{3.2cm}
    >{\centering\arraybackslash}p{2.2cm}
    >{\centering\arraybackslash}p{1.4cm}
    >{\centering\arraybackslash}p{1.4cm}
    }
    
    \toprule
    \multicolumn{2}{c}{Components} & \multicolumn{2}{c}{11-Dataset Average} \\
    \midrule
    Global Retention $R_G$ & Local Risk $D_L$ & HOS   & AUROC \\
    \midrule
    $\checkmark$     &       & 48.22 & 81.21 \\
          & $\checkmark$     & 63.34 & 81.61 \\
    $\checkmark$     & $\checkmark$     & \textbf{63.80} & \textbf{81.83} \\
    \bottomrule
    \end{tabular}}
    \caption{Component ablation of RRC, averaged over 11 benchmarks.}
    \label{tab:rrc_ablation}\end{table}

%% file: tabs/mask_outlet.tex
\begin{table}[t]
\centering
\small
\renewcommand{\arraystretch}{1.1}

\scalebox{0.77}{
    \begin{tabular}{llccc}
    \toprule
    \textbf{Metric} &
    \textbf{Group} &
    \shortstack{\textbf{Full} \textbf{RRC}} &
    \shortstack{\textbf{Mask} \textbf{Top-8}} &
    \shortstack{\textbf{Random} \textbf{mask}} \\
    \midrule
    
    \multirow{5}{*}{\shortstack[c]{Unknown\\recovery (\%)}} 
    & 11D mean  & 43.88 & 15.67 & 43.73 \\
    & Q1 (low)  & 58.25 & 25.83 & 58.15 \\
    & Q2        & 51.23 & 19.46 & 51.16 \\
    & Q3        & 40.86 & 15.59 & 40.66 \\
    & Q4 (high) & 28.18 &  9.51 & 28.02 \\
    
    \midrule
    
    \shortstack[c]{HOS/AUROC (\%)}
    & 11D mean
    & 63.80/81.83
    & 49.48/81.59
    & 63.77/81.86 \\
    
    \bottomrule
    \end{tabular}
}

\caption{Counterfactual verification of semantic exits. Unknown recovery is evaluated on unknown samples falsely accepted by MCM.}
\label{tab:outlet_counterfactual}

\end{table}

%% file: tabs/dictionay_remove.tex
\begin{table}[t]
\centering
\small
\setlength{\tabcolsep}{5.5pt}
\renewcommand{\arraystretch}{1}

\scalebox{0.84}{
    \begin{tabular}{
        >{\raggedright\arraybackslash}p{4.4cm}
        >{\centering\arraybackslash}p{2.1cm}
        >{\centering\arraybackslash}p{2.1cm}
    }
    
    \toprule
    \textbf{Exit dictionary}
    &
    \shortstack{\textbf{RRC-only}\\\textbf{HOS / AUROC}}
    &
    \shortstack{\textbf{RRC+RMC}\\\textbf{HOS / AUROC}}
    \\
    \midrule
    
    Original
    & 63.80 / 81.83
    & \textbf{65.01 / 82.96}
    \\
    
    $-$ Exact matches and synonyms
    & 63.72 / 81.66
    & \textbf{64.95 / 82.75}
    \\
    
    \bottomrule
    \end{tabular}
}

\caption{Unknown-label leakage audit. Jointly removing exits that exactly match unknown class names or belong to the same WordNet synset has negligible impact on performance.}
\label{tab:semantic_overlap}
\end{table}

%% file: tabs/comparsion_with_neglabel.tex
\begin{table}[t]
\centering
\small
\setlength{\tabcolsep}{4.0pt}
\renewcommand{\arraystretch}{1.05}
\begin{tabular}{lccc}
\toprule
\multirow{2}{*}{Scoring rule}
& \multicolumn{3}{c}{Semantic dictionary} \\
\cmidrule(lr){2-4}
& NegLabel & NegRefine & Ours \\
\midrule
NegLabel
& 54.40 / 77.21
& 53.17 / 78.31
& 56.05 / 79.57 \\
NegRefine
& 55.29 / 78.06
& 53.78 / 77.89
& 54.03 / 77.87 \\
RRC
& \textbf{61.74 / 80.81}
& \textbf{60.20 / 80.04}
& \textbf{63.80 / 81.83} \\
\bottomrule
\end{tabular}
\caption{Cross-evaluation of scoring rules and semantic dictionaries on 11 datasets. Each cell reports HOS/AUROC.}
\label{tab:dictionary_score}
\end{table}

%% file: sections/appendix.tex
\appendix

\twocolumn[\begin{center}
    {\Large \bfseries Appendix}
  \end{center}
  \vspace{1em}
]

\section{Experimental Settings}
\label{appendix:Experimental Settings}
\paragraph{Hyperparameter settings and Implementation Details.}
We use frozen CLIP ViT-B/16 and set the CLIP logit scale to
$\alpha=100$ and the known-energy parameter to $\beta=2.0$.
We use $m=32$ exits for global
retention and $k=8$ exits for local risk estimation. The local-risk
temperature and weight are set to $\tau_D=5.0$ and $\lambda_D$=0.15,
respectively. The online threshold uses a window size of $W=512$.

For RMC, $\operatorname{TopKSim}$ averages the cosine similarities
of the $\min(16,|\mathcal M|)$ nearest stored features and returns
zero for an empty memory. We set the support-contrast temperature
to $\tau_s=0.08$. The known-side and unknown-side residual
corrections share the same target strength $\lambda_{\Delta}=0.05$.
In implementation, we linearly warm up the effective coefficient
over the first $512$ test samples, using
$\lambda_{\Delta,t}=\lambda_{\Delta}\min(1,t/512)$
in place of $\lambda_{\Delta}$ in Eq.~(10) during warm-up.
Thus, the fixed value $\lambda_{\Delta}=0.05$ reported in the
main paper denotes the coefficient after warm-up. Each known-class
memory stores at most $128$ features, whereas the unknown memory
stores at most $4{,}096$ features; FIFO replacement is used when
a memory reaches its capacity.

\paragraph{Evaluation metrics.}
We report known-class accuracy $\mathrm{Acc}_K$, unknown-rejection
accuracy $\mathrm{Acc}_U$, and their harmonic mean
\[
\mathrm{HOS}
=
\frac{2\,\mathrm{Acc}_K\mathrm{Acc}_U}
{\mathrm{Acc}_K+\mathrm{Acc}_U}.
\]

We also report AUROC for known--unknown separation. Unknown samples are
treated as the positive class. For scores where larger values indicate
known samples, we negate the score when computing AUROC. This convention
affects only evaluation and does not change prediction or online
adaptation. Results are averaged over three shuffled test streams.

\subsection{Dataset Splits and Class Cardinalities}
\label{app:splits}

\paragraph{Within-dataset open-set protocol.}
For the 11-dataset benchmark, we sort class names lexicographically and
use the last approximately $25\%$ classes as unknown classes. The remaining
classes form the known label space. The semantic \emph{Near} and \emph{Far}
splits preserve the same class cardinalities, while changing the identities of
the selected unknown classes according to the text-semantic procedure described
in Appendix~\ref{appendix:semantic_split}. 

\input{tabs/appendix/dataset_classes_and_ratio}

\paragraph{Oxford-Pets-to-OOD protocol.}
Following AdaND, we use all images from the official
train val and test annotations of Oxford-IIIT Pets as the
unlabeled ID stream, covering all 37 breed classes. For each
OOD source, iNaturalist, DTD/Texture, Places, or SUN, we
sample the same number of OOD images as ID images and
globally shuffle the combined stream. All OOD images are
assigned to a single aggregated unknown label for evaluation.
Thus, each task contains 37 known classes and one unknown
super-class, with a 1:1 ID/OOD image ratio.

\input{tabs/appendix/branches}

\subsection{Semantic Exit Dictionary Construction}
\label{app:dictionary}

For each dataset and known-class configuration, we construct a
semantic exit dictionary using only the corresponding known-class
names $\mathcal{Y}_K$ and a fixed WordNet lexical resource. The
construction does not access target images, test-stream statistics,
hidden unknown-class names, unknown labels, or external OOD samples.
Its purpose is not to predict the unknown categories, but to retrieve
task-relevant lexical alternatives that are semantically related to
the known domain while remaining distinct from the known labels.
Once constructed, the dictionary is fixed across stream orders and
online runs associated with the same known-class configuration. For
a cross-dataset ID setting, the same ID-specific dictionary is also
fixed across all external OOD sources.

For object-centric datasets, we provide the known-class names and a
predefined list of admissible WordNet branch files to
\texttt{GPT-5.4} through the Responses API with high reasoning effort
and \texttt{store=False}. The model is instructed to select
$3$--$6$ existing branches and assign each selected branch a
\texttt{high}, \texttt{medium}, or \texttt{low} priority. The
requested range is a routing guideline rather than a source of new
vocabulary: all returned filenames are validated against the fixed
admissible list, and the model cannot introduce a new branch or
candidate term. The routing prompt is:

\begin{quote}
You are routing retrieval over a fixed WordNet-style lexical resource for rigorous open-set vocabulary construction.

Important rules:
\begin{enumerate}
    \item Do not infer or mention any benchmark or dataset name.
    \item Do not output hidden unknown class names.
    \item Do not propose final labels.
    \item Only select branch files from the provided list.
    \item For each selected branch, assign one priority from \texttt{high}, \texttt{medium}, or \texttt{low}.
\end{enumerate}
Select 3--6 branches useful for building same-domain but non-identical semantic alternatives. Return JSON only:
\begin{verbatim}
{
"selected_branches":
[
{"file": "noun.object.txt", 
"priority": "high",
  "reason": "brief reason"}
]
}.
\end{verbatim}
\end{quote}

\input{tabs/appendix/near_res}

\input{tabs/appendix/far_res}

\input{tabs/appendix/more_id_ood}

If fewer than three valid branches are returned for an object-centric
dataset, unused branches are appended from the fixed admissible list
in a predefined order and assigned medium priority. This fallback
does not change the lexical resource or introduce LLM-generated
words. DTD instead uses the fixed adjective branch, while UCF101
uses the fixed action-, event-, and process-related branches.
Table~\ref{tab:semantic_branches} reports the branches and priorities
used under the default within-dataset split. Dictionaries for the
Near, Far, and cross-dataset settings are constructed separately
from their corresponding known-class lists.

We collect lexical entries only from the selected branches, normalize
and deduplicate them, and remove candidates that exactly match a
known-class name. Candidate terms and known classes are encoded using
the frozen CLIP text encoder with the same prompt-ensemble procedure.
Given a set of generic prompt templates $\mathcal{P}$, the normalized
text representation of a term $u$ is defined as
\begin{equation}
t(u)=
\frac{
    \frac{1}{|\mathcal{P}|}
    \sum_{p\in\mathcal{P}}
    \operatorname{Norm}\!\left(
        E_{\mathrm{text}}\!\left(p(u)\right)
    \right)
}{
    \left\|
    \frac{1}{|\mathcal{P}|}
    \sum_{p\in\mathcal{P}}
    \operatorname{Norm}\!\left(
        E_{\mathrm{text}}\!\left(p(u)\right)
    \right)
    \right\|_2
}.
\label{eq:text-representation}
\end{equation}

For candidate $w_i$, let
\[
v_{ic}=t(w_i)^\top t(y_c)
\]
denote its cosine similarity to known class $y_c$. We then compute
\begin{align}
s_i &= \frac{1}{|\operatorname{Top5}(i)|}\sum_{c\in\operatorname{Top5}(i)} v_{ic},
\qquad m_i = \max_c v_{ic}, \\
p_i &= m_i - s_i.
\end{align}
Here, $s_i$ measures broad semantic support from several related
known classes, $m_i$ measures the closest known-class similarity,
and $p_i$ captures whether the candidate is dominated by a single
known class. Candidates with $m_i\geq0.95$ are removed as
near-duplicate known-label alternatives. The remaining candidates
are ranked by
\[
r_i=
\operatorname{z}(s_i)
-0.8\,\operatorname{z}(p_i)
-0.4\,\operatorname{z}(m_i)
+0.5\,b_i,
\]
where $\operatorname{z}(\cdot)$ denotes standardization over the
current filtered candidate pool, and
$b_i\in\{1,0.5,0\}$ corresponds to a high-, medium-, or low-priority
source branch. Thus, CLIP similarity provides the main ranking
signal, while the routed branch priority acts only as a soft
relevance bonus.

To avoid concentrating the dictionary around a few known classes or
WordNet branches, we construct a shortlist balanced across source
branches and nearest-known-class groups. Each candidate is assigned
to its closest known class,
\[
g_i=\arg\max_c v_{ic},
\]
and high-ranked candidates are selected subject to branch- and
group-level caps. The LLM reviews only this fixed shortlist and can
refer only to candidates already present in it. The review prompt is:

\begin{quote}
\noindent\textbf{Key Review Prompt:}\\[4pt]
You are filtering candidate labels for a zero-shot open-set recognition vocabulary.

Rules:
\begin{enumerate}
    \item Do not infer any benchmark name or hidden unknown classes.
    \item Do not invent new labels.
    \item Keep only generic, reusable, same-domain alternatives that are semantically distinct from the known labels.
    \item Drop labels that are too specific, too abstract, malformed, or trivial variants of known classes.
    \item If a candidate is plausible but not strong enough, omit it from both keep and drop.
\end{enumerate}
Return JSON only:
\begin{verbatim}
{
"keep": ["label1", "label2"],
"drop": [
{"label": "labelx", 
"reason": "brief reason"}
]
}.
\end{verbatim}
\end{quote}

Candidates omitted from both lists are treated as neutral. The review
outputs are used as constrained selection signals together with the
CLIP rank and branch-level keep statistics; they do not expand the
candidate vocabulary. In the branch-aware soft-ranking stage, the
score is
\begin{equation}
\begin{aligned}
\widetilde r_i
&= r_i + 2.0\,\rho_{a(i)}
   + 0.4\,\mathbb{I}\big[a(i)\in\mathcal{B}_{\mathrm{con}}\big] \\
&\quad + 0.5\,\mathbb{I}\big[w_i\text{ is marked \texttt{keep}}\big].
\end{aligned}
\label{eq:branch-aware-ranking}
\end{equation}
Here, $a(i)$ denotes the source branch of $w_i$,
$\rho_{a(i)}$ is the fraction of reviewed candidates from that branch
that are marked as \texttt{keep}, and
$\mathcal{B}_{\mathrm{con}}$ is the predefined set of concrete
WordNet branches. The LLM therefore acts as a constrained reviewer
and provides a soft branch-reliability signal over a fixed lexical
pool, rather than generating potential unknown labels.

Final exits are selected using the same branch and nearest-known-class
balancing strategy. We target $Q_{\mathrm{tar}}=128$ exits for
object-centric datasets and UCF101, and $Q_{\mathrm{tar}}=96$
adjective exits for DTD. If the balanced selection does not reach
the target size, the remaining slots are filled deterministically
from unused valid WordNet candidates in descending rank order.
This backfilling does not reintroduce exact known-label matches,
candidates removed by the similarity threshold, or LLM-generated
terms. It does not consult hidden unknown labels; potential accidental
overlaps with unknown class names are assessed only in the post-hoc
leakage audit reported in Table~6 of the main paper.

\paragraph{Semantic Near/Far Splits.}
\label{appendix:semantic_split}
Besides the default lexicographic split, we construct two semantic
splits using only class names. Let $\mathcal{C}=\{c_i\}_{i=1}^{N}$
denote all classes of a dataset. We encode each class using CLIP
ViT-B/16 and the same generic prompt templates.
Following Eq.~\eqref{eq:text-representation}, the normalized text
prototype of class $c_i$ is $\mathbf{t}_i=\mathbf{t}(c_i)$, and the
class-level semantic affinity is defined as
$s_{ij}=\mathbf{t}_i^\top\mathbf{t}_j$.

We greedily select $N_U$ unknown classes. At iteration $r$,
let $\mathcal{R}_r$ be the classes not selected as unknown so far. For each
candidate $c_i\in\mathcal{R}_r$, its semantic proximity is
\begin{equation}
\begin{aligned}
q_r(c_i) &= \frac{1}{k_{\text{split}}}\sum_{j\in\operatorname{TopK}_{k_{\text{split}}}\big(\{s_{ij}\mid c_j\in\mathcal{R}_r\setminus\{c_i\}\big)} s_{ij}, \\
k_{\text{split}} &= 3.
\end{aligned}
\end{equation}

The \emph{Near} split selects the class with the largest $q_r(c_i)$ at each
step, yielding unknown classes semantically close to the remaining known
classes. In contrast, the \emph{Far} split selects the class with the smallest
$q_r(c_i)$, producing semantically distant unknown classes. After $N_U$
iterations, the selected set is used as the unknown label space and all
remaining classes form the known label space.

\paragraph{Initialization of Online Statistics.}
Before processing the test stream, each running statistic is
seeded with a single fixed prior. For confidence scores naturally
bounded in $[0,1]$, such as MCM, we use the midpoint value $0.5$.
For SECO, we use the same neutral initialization for the global
threshold, the known- and unknown-conditioned thresholds, and the
historical local-risk mean:
\begin{equation}
\theta_{\mathrm{init}}
=
\theta_{\mathrm{init}}^{K}
=
\theta_{\mathrm{init}}^{U}
=
\mu_{D,\mathrm{init}}
=
0.5.
\end{equation}
For score functions without a fixed numerical range, such as
logit- or energy-based scores, we use a class-count-dependent
empirical prior that is fixed in advance and is not tuned for
individual datasets or stream orders.

Before $W$ eligible observations are available, each statistic is
computed as the mean of its initialization prior and all eligible
preceding observations. Consequently, after $n$ eligible
observations, the initialization contributes a weight of only
$1/(n+1)$. Once at least $W$ observations are available, the
statistic is computed from the most recent $W$ eligible
observations, and the initialization prior no longer contributes.
The current sample is incorporated only after its prediction,
ensuring strictly causal online adaptation.

\section{Ablation Study}
\label{appendix:Ablation Study}

\paragraph{Robustness across CLIP Backbones}
\label{app:backbone}

We evaluate SECO with three CLIP backbones spanning different architectures and model scales: RN50, ViT-B/32, and ViT-L/14. As shown in Table~\ref{tab:backbone}, both RRC-only and the full SECO framework outperform all competing methods in terms of both HOS and AUROC across the three backbones, demonstrating that semantic exit competition is not tied to a particular visual encoder. Compared with the strongest baseline for each metric, SECO improves HOS/AUROC by 2.73/3.67 percentage points on RN50, 2.73/2.82 points on ViT-B/32, and 3.06/2.57 points on ViT-L/14. Moreover, SECO consistently improves upon RRC-only, with gains of 0.61/0.65, 0.98/0.78, and 1.24/0.93 HOS/AUROC points on RN50, ViT-B/32, and ViT-L/14, respectively. These results confirm that residual memory correction provides complementary benefits across both convolutional and Transformer-based CLIP models, while the overall performance of SECO improves with stronger backbone representations.

\input{tabs/appendix/RCC_ABLATION}

\paragraph{Detailed Results under Near and Far Splits.}
Tables~\ref{appendix:near_res} and~\ref{appendix:far_res}
provide the complete per-dataset results under the Near and Far
splits, complementing the averaged comparison reported in
Table~\ref{tab:split_results}. The Near split selects unknown
classes that are semantically close to the remaining known classes
and therefore creates stronger competition within the CLIP
representation space. 
Under this challenging setting, RRC-only
already achieves the best average performance among all compared
baselines, reaching 61.14\% HOS and 76.29\% AUROC. 
Incorporating
RMC further improves the averages to 62.05\% HOS and 76.91\%
AUROC, corresponding to gains of 0.91 and 0.62 percentage points,
respectively. Compared with the strongest competing baselines,
SECO improves the average HOS by 1.18 points over MaxLogit and
the average AUROC by 0.75 points over ROSITA.

Under the Far split, where the selected unknown classes are
semantically more distant from the known label space, SECO
achieves 61.26\% HOS and 80.79\% AUROC. These results improve
upon RRC-only by 0.96 and 0.30 points, respectively, and exceed
the strongest competing baselines by 2.52 HOS points over ROSITA
and 0.58 AUROC points over NegRefine. Although the effect of
memory correction varies across individual datasets, it consistently
improves the average performance under both semantic splits.
Together, these results show that semantic exit competition remains
effective across substantially different known--unknown semantic
relationships, while RMC provides complementary gains by exploiting
reliable visual evidence accumulated from the test stream.

\paragraph{Detailed Ablation of RRC.}
Table~\ref{appendix:rrc_ablation_details} reports the
per-dataset results of the RRC component ablation. Using only
global retention ($R_G$) provides competitive AUROC on several
datasets but results in substantially lower HOS, suggesting that
known-space evidence alone cannot reliably identify unknown
samples. In contrast, local exit risk ($D_L$) produces a large
improvement in HOS and constitutes the primary source of
open-set discrimination. Combining the two components achieves
the best average performance, reaching 63.80\% HOS and
81.83\% AUROC. Although either individual component can yield
the highest result on a small number of datasets, their combination
provides the most balanced and consistent performance across the
11 benchmarks.

\begin{figure}[h]
    \centering
    \includegraphics[width=0.80\linewidth]{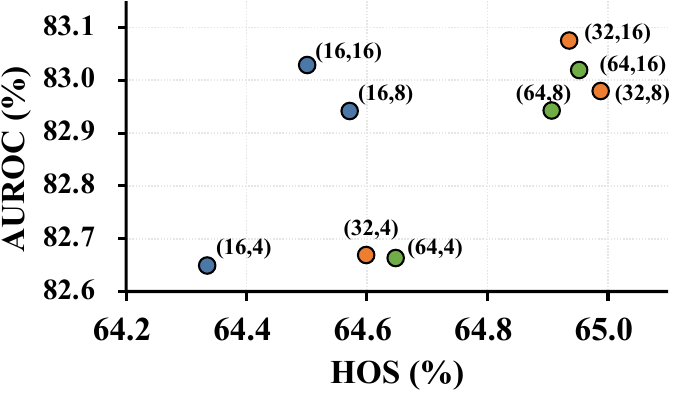}
\caption{Sensitivity to the numbers of top-ranked exits $m$ and dangerous
exits $k$. Results are averaged over 11 benchmarks. }
    \label{fig:m_and_k}
\end{figure}

\input{tabs/different_backbone}

\input{tabs/appendix/unknown_ratio}

\paragraph{Sensitivity to $m$ and $k$.}
Figure~\ref{fig:m_and_k} studies the numbers of top-ranked
semantic exits $m$ used for global retention and dangerous exits $k$
used for local risk estimation. SECO remains stable over a broad range
of configurations. Increasing $k$ from $4$ generally improves both HOS
and AUROC, showing that considering multiple competitive exits provides
more reliable local-risk estimation. In contrast, varying $m$ has a
smaller effect once sufficient global exit evidence is included.
The setting $m=32$ and $k=8$ achieves a favorable balance between HOS
and AUROC and is therefore used in all experiments.

\paragraph{Additional Cross-Dataset Evaluation.}
To further evaluate SECO under conventional cross-dataset
unknowns beyond the Oxford-Pets setting in the main paper, we
follow the ID-to-OOD protocol of AdaND ~\cite{2025_iclr_zs_ntta} and
construct eight additional open-set streams. Food101 and Stanford
Cars are separately treated as the in-distribution (ID) domains,
while iNaturalist, SUN, DTD (Texture), and Places are used as four
independent out-of-distribution (OOD) sources. Food101 adopts its official test samples across 101 classes, while Stanford Cars follows the standard official split covering all 196 classes. For each ID–OOD pair, we uniformly sample an equal number of OOD images matching the count of ID images, discard their original class labels, and assign all OOD samples to a unified unknown label, yielding a data stream with a 1:1 ID/OOD image ratio. All methods are evaluated on exactly the same
stream, and no OOD labels, validation data, or source-domain
training images are used during adaptation. For each ID dataset,
one semantic-exit dictionary is constructed using only its complete
known-class list and is kept fixed across all four OOD sources.
As shown in Table~\ref{tab:food101_cars_results}, SECO achieves
92.73\% HOS and 99.77\% AUROC on average with Food101 as ID,
improving RRC-only by 5.31 and 0.04 percentage points,
respectively. With Stanford Cars as ID, SECO obtains 78.69\% HOS
and 100.00\% AUROC, improving RRC-only by 2.22 HOS points while
maintaining the same average AUROC. The HOS improvement over
RRC-only is consistent across all eight ID--OOD pairs, showing that
residual memory correction remains beneficial when unknown
samples originate from external datasets. Although NegLabel or
AdaND  attains the highest HOS in some settings, SECO remains
highly competitive and preserves nearly perfect known--unknown
separability.

\paragraph{Varying unknown sample ratios.}
We fix the lexicographic $25\%$ known/unknown class split, the known-class
classifier, and the semantic-exit dictionary, and vary only the proportion of
unknown images in the online stream from $10\%$ to $70\%$. For a target ratio
$r$, we retain all $n_K^{img}$ known test images and sample
$n_U^{img}=\operatorname{round}\!\left(\frac{r}{1-r}n_K^{img}\right)$ images from the fixed
unknown-class pool. Sampling is performed without replacement when possible;
if $n_U^{img}$ exceeds the pool size, all unknown images are retained and the
remainder is sampled with replacement. For each ratio, the combined stream is
globally shuffled using the same three random seeds for all methods, and results
are averaged over the three stream orders and six representative datasets. As
shown in Table~\ref{tab:unknown_ratio}, SECO achieves the best HOS for unknown
ratios from $10\%$ to $60\%$ and remains competitive in AUROC under
unknown-dominated streams, demonstrating robustness to substantial changes in
the test-time class prior.

\input{tabs/appendix/memory_purity}

\input{tabs/appendix/time_mem}

\paragraph{Efficiency Analysis.}
We compare the end-to-end computational efficiency of different methods on DTD using CLIP ViT-B/16. All experiments are conducted on a single NVIDIA Tesla A40 GPU and an Intel(R) Xeon(R) Gold 5220 CPU, using Python 3.11 and PyTorch 2.1.2. All methods are evaluated in FP16 precision under the same hardware and software environment. As shown in Table~\ref{tab:efficiency}, our full RRC+RMC framework achieves the lowest end-to-end latency and peak GPU memory consumption, processing all 1,692 images in 30.46 seconds, corresponding to 18.00 ms per image, while using only 804 MB of peak GPU memory. It is $1.74\times$, $1.91\times$, and $1.41\times$ faster than ROSITA, AdaND, and DOCO, respectively, while requiring substantially less GPU memory. Compared with the optimization-based TPT, our method is approximately $19.6\times$ faster and reduces peak GPU memory usage by 55.9\%. Although ROSITA has a lower CPU proportional set size (PSS), our method maintains moderate CPU memory consumption and provides a favorable overall balance between runtime and GPU memory efficiency. These results demonstrate that SECO requires only lightweight online statistics and memory operations, avoids costly parameter updates, and is suitable for efficient online test-time adaptation.

\paragraph{Memory purity analysis.}
We directly examine whether danger-aware admission reduces memory
contamination. The two variants use the same input streams, RRC scores,
online thresholds, and support-contrast calibration, and differ only in
whether the danger-aware criterion is applied during memory admission.
Inference remains strictly causal: each sample $x_t$ is first evaluated
using $\mathcal{M}_{t-1}$ and is considered for insertion into
$\mathcal{M}_{t}$ only after its prediction is produced. 
Ground-truth labels are used exclusively for post-hoc evaluation.
Known-memory purity is defined as the fraction of entries in the known
memories whose ground-truth class agrees with the cached pseudo-class.
Unknown-to-known contamination measures the fraction of entries in the
known memories that originate from true unknown samples, while
unknown-memory purity measures the fraction of entries in the unknown
memory that originate from true unknown samples.
As shown in Table~\ref{tab:memory_purity}, enabling danger-aware admission
increases known-memory purity from $68.10\%$ to $73.44\%$, reduces
unknown-to-known contamination from $10.07\%$ to $7.13\%$, and increases
unknown-memory purity from $54.91\%$ to $56.12\%$. These results indicate
that the danger-aware admission rule filters unreliable samples and
improves the quality of both known and unknown memories.

%% file: tabs/appendix/dataset_classes_and_ratio.tex
\begin{table}[h]
\centering
\small
\setlength{\tabcolsep}{1.5pt}
\begin{tabular}{lrrr|lrrr}
\toprule
\textbf{Dataset} & \textbf{$N_K$} & \textbf{$N_U$} & \textbf{$\rho_U$} &
\textbf{Dataset} & \textbf{$N_K$} & \textbf{$N_U$} & \textbf{$\rho_U$} \\
\midrule
Caltech101      & 75  & 26  & 19.31\% & DTD            & 36  & 11 & 23.40\% \\
EuroSAT         & 8   & 2   & 20.37\% & FGVC Aircraft  & 75  & 25 & 24.99\% \\
Food101         & 76  & 25  & 24.75\% & Oxford Flowers & 77  & 25 & 25.74\% \\
Oxford Pets     & 28  & 9   & 24.20\% & Stanford Cars  & 147 & 49 & 25.03\% \\
SUN397          & 298 & 99  & 24.94\% & UCF101         & 76  & 25 & 24.53\% \\
ImageNet   & 750 & 250 & 25.00\% &                &     &    &         \\
\bottomrule
\end{tabular}
\caption{Numbers of known ($N_K$) and unknown ($N_U$) classes in the within-dataset OS-TTA protocol.
$\rho_U$ denotes the percentage of unknown samples in the actual test stream.}
\label{tab:vatb_class_counts}
\end{table}

%% file: tabs/appendix/branches.tex
\begin{table}[t]
\centering
\small
\setlength{\tabcolsep}{2pt}
\renewcommand{\arraystretch}{1.08}
\resizebox{\linewidth}{!}{
    \begin{tabular}{ll}
    \toprule
    Dataset & Selected semantic branches \\
    \midrule
    Caltech101 &
    artifact (H), object (H), plant (M), body (M), location (M) \\
    
    DTD &
    adj.all (H) \\
    
    EuroSAT &
    location (H), plant (H), artifact (H), object (M), substance (M) \\
    
    FGVC Aircraft &
    artifact (H), object (H), act (M), location (M), shape (M) \\
    
    Food101 &
    object (H), substance (H), plant (M), artifact (M), act (M) \\
    
    Oxford Flowers &
    plant (H), object (H), location (M), attribute (M), substance (M) \\
    
    Oxford Pets &
    body (H), attribute (H), act (M), location (M), shape (M) \\
    
    Stanford Cars &
    artifact (H), object (H), act (M), location (M), substance (M) \\
    
    SUN397 &
    location (H), artifact (H), object (M), plant (M), shape (M) \\
    
    UCF101 &
    act (H), event (M), process (M) \\
    
    ImageNet &
    object (H), plant (H), artifact (M), body (M), adj.all (L) \\
    \bottomrule
    \end{tabular}
}
\caption{
WordNet branches used for semantic-exit construction under the
default within-dataset split. H/M/L denote high, medium, and low
routing priorities, respectively. Dictionaries for other
known-class configurations are constructed separately from their
corresponding known-class lists.
}
\label{tab:semantic_branches}
\end{table}

%% file: tabs/appendix/near_res.tex
\begin{table*}[t]
  \centering
  \renewcommand{\arraystretch}{1}
  \scalebox{0.78}{
    \begin{tabular}{
    >{\centering\arraybackslash}p{2.9cm}
    >{\centering\arraybackslash}p{1.15cm}
    >{\centering\arraybackslash}p{1.15cm}
    >{\centering\arraybackslash}p{1.15cm}
    >{\centering\arraybackslash}p{1.15cm}
    >{\centering\arraybackslash}p{1.15cm}
    >{\centering\arraybackslash}p{1.15cm}
    >{\centering\arraybackslash}p{1.15cm}
    >{\centering\arraybackslash}p{1.15cm}
    >{\centering\arraybackslash}p{1.15cm}
    >{\centering\arraybackslash}p{1.15cm}
    >{\centering\arraybackslash}p{1.15cm}
    >{\centering\arraybackslash}p{1.15cm}
    }

    \toprule
    \multirow{2}[2]{*}{\textbf{Method}}
    & \multicolumn{2}{c}{\textbf{ImageNet}}
    & \multicolumn{2}{c}{\textbf{Aircraft}}
    & \multicolumn{2}{c}{\textbf{Caltech101}}
    & \multicolumn{2}{c}{\textbf{Cars}}
    & \multicolumn{2}{c}{\textbf{DTD}}
    & \multicolumn{2}{c}{\textbf{EuroSAT}} \\
    \cmidrule(lr){2-3}
    \cmidrule(lr){4-5}
    \cmidrule(lr){6-7}
    \cmidrule(lr){8-9}
    \cmidrule(lr){10-11}
    \cmidrule(lr){12-13}

    & \textbf{HOS} & \textbf{AUROC}
    & \textbf{HOS} & \textbf{AUROC}
    & \textbf{HOS} & \textbf{AUROC}
    & \textbf{HOS} & \textbf{AUROC}
    & \textbf{HOS} & \textbf{AUROC}
    & \textbf{HOS} & \textbf{AUROC} \\
    \midrule

    MCM
    & 63.52 & 74.78
    & 31.51 & 54.43
    & 85.46 & 93.32
    & \textbf{56.73} & 64.08
    & 51.06 & 63.39
    & 47.39 & 60.57 \\

    MaxLogit
    & 63.34 & 79.97
    & 32.90 & 53.86
    & \textbf{85.85} & 93.77
    & 56.35 & 64.37
    & 51.55 & 63.60
    & 47.67 & 60.89 \\

    Energy
    & 61.43 & 79.00
    & 29.13 & 72.14
    & 79.67 & 91.03
    & 54.26 & 64.10
    & 45.82 & 60.59
    & 43.01 & 61.36 \\

    DOTA
    & 54.07 & 64.48
    & 34.80 & 54.70
    & 77.74 & 90.58
    & 55.37 & 65.07
    & \textbf{55.06} & 64.58
    & 46.88 & \textbf{70.12} \\

    TPT
    & 60.48 & 72.58
    & 26.12 & 38.12
    & 75.36 & 85.27
    & 52.63 & 62.22
    & 46.82 & \textbf{69.23}
    & 32.06 & 44.86 \\

    O-TPT
    & 62.99 & 74.33
    & 27.55 & 39.34
    & 77.04 & 87.35
    & 53.25 & 63.80
    & 44.64 & 67.74
    & 34.74 & 66.52 \\

    NegLabel
    & 59.48 & 76.71
    & 28.33 & 71.56
    & 80.20 & 88.58
    & 21.83 & 56.42
    & 46.54 & 60.02
    & \textbf{50.55} & 67.54 \\

    NegRefine
    & 56.02 & 77.59
    & 30.13 & 67.00
    & 80.19 & 89.31
    & 28.32 & 57.01
    & 48.88 & 60.99
    & 40.73 & 57.28 \\

    AdaND
    & 56.19 & 70.65
    & 31.55 & 51.79
    & 76.43 & 89.80
    & 28.21 & 62.91
    & 52.42 & 63.58
    & 36.14 & 55.28 \\

    ROSITA
    & 63.43 & 78.96
    & \textbf{34.97} & 73.24
    & 80.16 & 91.38
    & 55.22 & \textbf{65.39}
    & 48.31 & 62.45
    & 37.93 & 68.97 \\

    UniEnt-CLIP
    & 6.67 & 51.01
    & 33.81 & 67.57
    & 82.89 & 89.93
    & 46.86 & 59.29
    & 52.74 & 62.86
    & 31.81 & 53.44 \\

    DOCO-CLIP
    & 64.56 & \textbf{80.07}
    & 24.22 & 60.65
    & 80.22 & 91.52
    & 56.00 & 64.69
    & 48.06 & 62.35
    & 25.56 & 68.00 \\

    \hdashline

    \cellcolor{black!50}\textbf{RRC-only}
    & \textbf{64.76} & 79.74
    & 32.17 & 73.81
    & 85.40 & \textbf{94.04}
    & 53.76 & 61.32
    & 49.72 & 63.48
    & 44.83 & 63.20 \\

    \textbf{SECO}
    & 64.22 & 78.99
    & 31.67 & \textbf{77.00}
    & 85.78 & 93.45
    & 55.45 & 63.25
    & 50.18 & 63.39
    & 48.10 & 63.97 \\

    \midrule
    \midrule

    \multirow{2}[2]{*}{\textbf{Method}}
    & \multicolumn{2}{c}{\textbf{Flower102}}
    & \multicolumn{2}{c}{\textbf{Food101}}
    & \multicolumn{2}{c}{\textbf{Pets}}
    & \multicolumn{2}{c}{\textbf{SUN397}}
    & \multicolumn{2}{c}{\textbf{UCF101}}
    & \multicolumn{2}{c}{\textbf{AVG.}} \\
    \cmidrule(lr){2-3}
    \cmidrule(lr){4-5}
    \cmidrule(lr){6-7}
    \cmidrule(lr){8-9}
    \cmidrule(lr){10-11}
    \cmidrule(lr){12-13}

    & \textbf{HOS} & \textbf{AUROC}
    & \textbf{HOS} & \textbf{AUROC}
    & \textbf{HOS} & \textbf{AUROC}
    & \textbf{HOS} & \textbf{AUROC}
    & \textbf{HOS} & \textbf{AUROC}
    & \textbf{HOS} & \textbf{AUROC} \\
    \midrule

    MCM
    & 64.32 & 73.99
    & 73.80 & 83.27
    & 66.05 & 74.56
    & \textbf{61.88} & 70.50
    & 59.51 & 66.05
    & 60.11 & 70.81 \\

    MaxLogit
    & 66.61 & 76.81
    & 75.81 & 84.51
    & 68.41 & 75.56
    & 60.79 & 72.57
    & 60.24 & 67.94
    & 60.87 & 72.17 \\

    Energy
    & 68.84 & 81.70
    & 74.87 & 89.13
    & 72.20 & 82.88
    & 56.67 & 68.91
    & 54.90 & 69.23
    & 58.25 & 74.55 \\

    DOTA
    & 60.62 & 70.34
    & 64.00 & 79.02
    & 48.85 & 69.24
    & 52.65 & 64.86
    & 42.10 & 61.24
    & 53.83 & 68.57 \\

    TPT
    & 67.23 & 80.14
    & 56.16 & 81.89
    & 51.96 & 79.09
    & 52.96 & 69.52
    & 59.72 & 81.05
    & 52.86 & 69.45 \\

    O-TPT
    & 68.38 & 80.21
    & 58.74 & 84.77
    & 56.92 & 76.64
    & 52.09 & 73.01
    & 56.85 & \textbf{84.20}
    & 53.93 & 72.54 \\

    NegLabel
    & 65.42 & 78.94
    & 71.55 & 90.65
    & 67.33 & 83.56
    & 46.83 & 62.78
    & 44.31 & 64.00
    & 52.94 & 72.80 \\

    NegRefine
    & 60.16 & 75.32
    & 65.45 & \textbf{90.78}
    & 70.45 & \textbf{86.18}
    & 46.55 & 64.92
    & 42.27 & 64.02
    & 51.74 & 71.85 \\

    AdaND
    & 63.89 & 72.97
    & 49.47 & 79.51
    & 31.21 & 68.82
    & 51.90 & 69.63
    & 51.17 & 63.80
    & 48.05 & 68.07 \\

    ROSITA
    & \textbf{70.25} & 81.73
    & 76.92 & 89.71
    & 74.29 & 84.99
    & 58.78 & 70.37
    & 57.17 & 70.55
    & 59.77 & 76.16 \\

    UniEnt-CLIP
    & 60.91 & 72.77
    & 11.77 & 50.99
    & 65.09 & 74.68
    & 44.68 & 56.80
    & 56.19 & 63.61
    & 44.86 & 63.90 \\

    DOCO-CLIP
    & 69.47 & \textbf{81.80}
    & 77.35 & 89.08
    & \textbf{74.80} & 83.01
    & 58.11 & 70.04
    & 57.69 & 70.20
    & 57.82 & 74.67 \\

    \hdashline

    \cellcolor{black!50}\textbf{RRC-only}
    & 64.94 & 77.53
    & 77.43 & 87.22
    & 72.68 & 85.30
    & 61.28 & \textbf{74.27}
    & \textbf{65.53} & 79.26
    & 61.14 & 76.29 \\

    \textbf{SECO}
    & 67.41 & 78.24
    & \textbf{79.11} & 89.64
    & 73.96 & 85.47
    & 61.53 & 74.03
    & 65.11 & 78.60
    & \textbf{62.05} & \textbf{76.91} \\

    \bottomrule
    \end{tabular}}
    \caption{Comparison of open-set test-time adaptation performance across 11 datasets under the Near split.}
  \label{appendix:near_res}
\end{table*}

%% file: tabs/appendix/far_res.tex
\begin{table*}[t]
  \centering
  \renewcommand{\arraystretch}{1}
  \scalebox{0.78}{
    \begin{tabular}{
    >{\centering\arraybackslash}p{2.9cm}
    >{\centering\arraybackslash}p{1.15cm}
    >{\centering\arraybackslash}p{1.15cm}
    >{\centering\arraybackslash}p{1.15cm}
    >{\centering\arraybackslash}p{1.15cm}
    >{\centering\arraybackslash}p{1.15cm}
    >{\centering\arraybackslash}p{1.15cm}
    >{\centering\arraybackslash}p{1.15cm}
    >{\centering\arraybackslash}p{1.15cm}
    >{\centering\arraybackslash}p{1.15cm}
    >{\centering\arraybackslash}p{1.15cm}
    >{\centering\arraybackslash}p{1.15cm}
    >{\centering\arraybackslash}p{1.15cm}
    }

    \toprule
    \multirow{2}[2]{*}{\textbf{Method}}
    & \multicolumn{2}{c}{\textbf{ImageNet}}
    & \multicolumn{2}{c}{\textbf{Aircraft}}
    & \multicolumn{2}{c}{\textbf{Caltech101}}
    & \multicolumn{2}{c}{\textbf{Cars}}
    & \multicolumn{2}{c}{\textbf{DTD}}
    & \multicolumn{2}{c}{\textbf{EuroSAT}} \\
    \cmidrule(lr){2-3}
    \cmidrule(lr){4-5}
    \cmidrule(lr){6-7}
    \cmidrule(lr){8-9}
    \cmidrule(lr){10-11}
    \cmidrule(lr){12-13}

    & \textbf{HOS} & \textbf{AUROC}
    & \textbf{HOS} & \textbf{AUROC}
    & \textbf{HOS} & \textbf{AUROC}
    & \textbf{HOS} & \textbf{AUROC}
    & \textbf{HOS} & \textbf{AUROC}
    & \textbf{HOS} & \textbf{AUROC} \\
    \midrule

    MCM
    & 59.16 & 71.64
    & 21.77 & 36.72
    & 85.70 & 93.91
    & 49.99 & 62.81
    & 47.55 & 66.58
    & 42.81 & 65.63 \\

    MaxLogit
    & 52.08 & 66.45
    & 25.82 & 69.11
    & 69.45 & 85.87
    & 61.89 & 91.73
    & 41.42 & 62.25
    & 44.93 & 69.89 \\

    Energy
    & 54.62 & 68.89
    & 26.88 & 64.07
    & 71.52 & 88.77
    & 62.98 & 91.85
    & 44.26 & 64.97
    & 45.92 & 70.46 \\

    DOTA
    & 56.61 & 68.71
    & 22.70 & 34.13
    & 79.42 & 90.32
    & 45.36 & 51.31
    & \textbf{52.53} & 65.74
    & 42.64 & 60.30 \\

    TPT
    & 58.32 & 70.79
    & 25.91 & 38.05
    & 74.51 & 85.07
    & 52.51 & 62.23
    & 47.12 & \textbf{69.33}
    & 32.62 & 44.60 \\

    O-TPT
    & \textbf{59.38} & 72.91
    & \textbf{27.44} & 39.44
    & 76.94 & 87.32
    & 53.07 & 63.76
    & 45.10 & 67.87
    & 34.82 & 66.85 \\

    NegLabel
    & 53.06 & 72.21
    & 22.37 & \textbf{71.28}
    & 83.29 & 93.85
    & 45.41 & 91.88
    & 37.35 & 56.36
    & 42.45 & 72.04 \\

    NegRefine
    & 54.56 & \textbf{76.57}
    & 24.55 & 70.56
    & 84.6 & 95.87
    & 42.05 & 91.66
    & 43.71 & 60.11
    & 42.19 & 63.21 \\

    AdaND
    & 58.93 & 75.42
    & 19.34 & 31.45
    & 79.54 & 92.70
    & 41.69 & 61.95
    & 43.96 & 65.49
    & 36.65 & 60.69 \\

    UniEnt-CLIP
    & 27.84 & 46.98
    & 20.28 & 41.40
    & 84.55 & 91.27
    & 41.81 & 71.36
    & 49.27 & 66.69
    & \textbf{59.48} & \textbf{89.18} \\

    ROSITA
    & 55.01 & 69.90
    & 25.04 & 63.07
    & 71.83 & 88.75
    & 64.02 & 91.93
    & 44.99 & 65.49
    & 51.78 & 80.45 \\

    DOCO-CLIP
    & 54.48 & 68.70
    & 14.43 & 53.67
    & 71.11 & 87.94
    & \textbf{64.21} & 91.93
    & 43.21 & 64.55
    & 13.88 & 84.19 \\

    \hdashline

    \cellcolor{black!50}\textbf{RRC-only}
    & 53.43 & 67.95
    & 24.04 & 67.71
    & \textbf{88.04} & \textbf{96.67}
    & 60.76 & 90.54
    & 43.75 & 66.48
    & 47.74 & 76.23 \\

    \textbf{SECO}
    & 54.47 & 69.92
    & 24.12 & 66.64
    & 88.01 & 95.28
    & 63.22 & \textbf{92.06}
    & 42.43 & 66.19
    & 46.15 & 72.94 \\

    \midrule
    \midrule

    \multirow{2}[2]{*}{\textbf{Method}}
    & \multicolumn{2}{c}{\textbf{Flower102}}
    & \multicolumn{2}{c}{\textbf{Food101}}
    & \multicolumn{2}{c}{\textbf{Pets}}
    & \multicolumn{2}{c}{\textbf{SUN397}}
    & \multicolumn{2}{c}{\textbf{UCF101}}
    & \multicolumn{2}{c}{\textbf{AVG.}} \\
    \cmidrule(lr){2-3}
    \cmidrule(lr){4-5}
    \cmidrule(lr){6-7}
    \cmidrule(lr){8-9}
    \cmidrule(lr){10-11}
    \cmidrule(lr){12-13}

    & \textbf{HOS} & \textbf{AUROC}
    & \textbf{HOS} & \textbf{AUROC}
    & \textbf{HOS} & \textbf{AUROC}
    & \textbf{HOS} & \textbf{AUROC}
    & \textbf{HOS} & \textbf{AUROC}
    & \textbf{HOS} & \textbf{AUROC} \\
    \midrule

    MCM
    & 64.42 & 74.26
    & 75.75 & 85.26
    & 71.72 & 80.04
    & 56.14 & 68.57
    & 64.94 & 77.90
    & 58.18 & 71.21 \\

    MaxLogit
    & 65.67 & 82.95
    & 72.61 & 88.13
    & 72.05 & 85.25
    & 56.33 & 78.35
    & 56.35 & 76.97
    & 56.24 & 77.90 \\

    Energy
    & 66.98 & 82.74
    & 74.17 & 89.28
    & 73.43 & 85.82
    & 57.96 & 79.05
    & 59.52 & 79.78
    & 58.02 & 78.70 \\

    DOTA
    & 63.21 & 73.84
    & 70.80 & 82.25
    & 61.35 & 75.49
    & 49.71 & 59.23
    & 57.17 & 70.68
    & 54.68 & 66.55 \\

    TPT
    & 66.32 & 79.55
    & 55.60 & 81.63
    & 53.85 & 79.27
    & 52.20 & 69.17
    & 58.90 & 80.64
    & 52.53 & 69.12 \\

    O-TPT
    & \textbf{68.70} & 80.48
    & 58.83 & 84.75
    & 57.03 & 76.64
    & 52.06 & 73.02
    & 57.00 & 84.13
    & 53.67 & 72.47 \\

    NegLabel
    & 64.49 & 82.71
    & 69.66 & 89.05
    & 75.09 & \textbf{91.81}
    & 52.32 & 76.46
    & 53.45 & 78.34
    & 54.45 & 79.64 \\

    NegRefine
    & 67.74 & \textbf{83.85}
    & 60.13 & 90.75
    & 72.81 & 91.18
    & 52.30 & 77.77
    & 52.66 & 80.74
    & 54.30 & 80.21 \\

    AdaND
    & 62.05 & 72.53
    & 65.37 & 84.25
    & 55.90 & 77.16
    & 54.37 & 68.66
    & 65.77 & 76.97
    & 53.05 & 69.75 \\

    UniEnt-CLIP
    & 59.28 & 74.01
    & 45.61 & 57.42
    & 66.72 & 78.42
    & 38.99 & 61.83
    & 63.87 & 81.61
    & 50.70 & 69.10 \\

    ROSITA
    & 66.54 & 82.55
    & 72.46 & 87.89
    & 76.09 & 86.65
    & \textbf{58.69} & \textbf{80.11}
    & 59.71 & 79.36
    & 58.74 & 79.65 \\

    DOCO-CLIP
    & 66.94 & 82.57
    & 74.86 & 89.09
    & 76.07 & 85.72
    & 58.11 & 79.00
    & 61.07 & 80.00
    & 54.40 & 78.85 \\

    \hdashline

    \cellcolor{black!50}\textbf{RRC-only}
    & 65.84 & 79.56
    & 77.92 & 90.09
    & 79.02 & 90.02
    & 57.63 & 76.15
    & 65.12 & 83.96
    & 60.30 & 80.49 \\

    \textbf{SECO}
    & 68.42 & 80.73
    & \textbf{81.59} & \textbf{93.33}
    & \textbf{80.25} & 90.10
    & 57.92 & 76.87
    & \textbf{67.32} & \textbf{84.67}
    & \textbf{61.26} & \textbf{80.79} \\

    \bottomrule
    \end{tabular}}
  \caption{Comparison of open-set test-time adaptation performance across 11 datasets under the Far split.}
  \label{appendix:far_res}
\end{table*}

%% file: tabs/appendix/more_id_ood.tex
\begin{table*}[t]
  \centering

  \small
  \renewcommand{\arraystretch}{1.12}
  \setlength{\tabcolsep}{7pt}

  \begin{tabular}{
    @{}
    l
    *{10}{S[table-format=3.2]}
    @{}
  }
    \toprule
    \multirow{2}{*}{Method}
      & \multicolumn{2}{c}{iNaturalist}
      & \multicolumn{2}{c}{Texture}
      & \multicolumn{2}{c}{Places}
      & \multicolumn{2}{c}{SUN}
      & \multicolumn{2}{c}{Avg.} \\
    \cmidrule(lr){2-3}
    \cmidrule(lr){4-5}
    \cmidrule(lr){6-7}
    \cmidrule(lr){8-9}
    \cmidrule(lr){10-11}
      & {HOS} & {AUROC}
      & {HOS} & {AUROC}
      & {HOS} & {AUROC}
      & {HOS} & {AUROC}
      & {HOS} & {AUROC} \\
    \midrule

    \multicolumn{11}{c}{\textbf{Food101}} \\ \hline
    \addlinespace[2pt]

    MCM
      & 84.78 & 95.25
      & 87.98 & 96.93
      & 88.09 & 97.68
      & 88.88 & 98.16
      & 87.43 & 97.01 \\

    MaxLogit
      & 91.36 & 99.63
      & 87.85 & 97.10
      & 92.37 & 99.85
      & 92.34 & 99.88
      & 90.98 & 99.12 \\

    Energy
      & 90.89 & 99.60
      & 85.40 & 95.85
      & 91.95 & 99.83
      & 91.72 & 99.83
      & 89.99 & 98.78 \\

    NegLabel
      & {\bfseries 93.60} & {\bfseries 100.00}
      & 91.38 & {\bfseries 99.58}
      & 93.09 & {\bfseries 100.00}
      & 93.45 & {\bfseries 100.00}
      & 92.88 & {\bfseries 99.90} \\

    ROSITA
      & 88.28 & 99.00
      & 80.54 & 92.49
      & 89.09 & 99.13
      & 89.23 & 99.41
      & 86.79 & 97.51 \\

    DOCO-CLIP
      & 90.81 & 99.53
      & 87.23 & 96.84
      & 92.17 & 99.82
      & 92.24 & 99.87
      & 90.61 & 99.02 \\

    AdaND 
      & 93.57 & 99.97
      & {\bfseries 92.09} & 99.53
      & {\bfseries 93.32} & 99.96
      & 93.46 & 99.97
      & {\bfseries 93.11} & 99.86 \\

    DOTA
      & 82.68 & 94.46
      & 85.96 & 95.56
      & 86.17 & 96.35
      & 86.58 & 96.72
      & 85.35 & 95.77 \\

    \addlinespace[2pt]
    \cmidrule(lr){1-11}
    \addlinespace[2pt]

    RRC-only
      & 88.39 & {\bfseries 100.00}
      & 85.60 & 98.94
      & 87.06 & 99.99
      & 88.63 & {\bfseries 100.00}
      & 87.42 & 99.73 \\

    SECO
      & 93.42 & {\bfseries 100.00}
      & 90.97 & 99.06
      & 93.06 & {\bfseries 100.00}
      & {\bfseries 93.48} & {\bfseries 100.00}
      & 92.73 & 99.77 \\

    \midrule

    \multicolumn{11}{c}{\textbf{Cars}} \\ \hline
    \addlinespace[2pt]

    MCM
      & 70.30 & 93.71
      & 74.63 & 98.90
      & 73.51 & 97.75
      & 73.97 & 98.28
      & 73.10 & 97.16 \\

    MaxLogit
      & 78.84 & {\bfseries 100.00}
      & 78.72 & 99.99
      & 78.57 & 99.96
      & 78.76 & 99.99
      & 78.72 & 99.99 \\

    Energy
      & 78.68 & 99.99
      & 78.25 & 99.94
      & 78.25 & 99.92
      & 78.56 & 99.98
      & 78.44 & 99.96 \\

    NegLabel
      & {\bfseries 79.68} & {\bfseries 100.00}
      & {\bfseries 79.39} & {\bfseries 100.00}
      & {\bfseries 78.93} & {\bfseries 99.99}
      & {\bfseries 79.51} & {\bfseries 100.00}
      & {\bfseries 79.38} & {\bfseries 100.00} \\

    ROSITA
      & 77.45 & {\bfseries 100.00}
      & 77.15 & 99.94
      & 77.26 & 99.94
      & 77.50 & 99.98
      & 77.34 & 99.97 \\

    DOCO-CLIP
      & 78.78 & {\bfseries 100.00}
      & 78.62 & 99.99
      & 78.47 & 99.95
      & 78.71 & 99.99
      & 78.65 & 99.98 \\

    AdaND 
      & 78.51 & 99.84
      & 78.66 & 99.93
      & 78.41 & 99.80
      & 78.62 & 99.90
      & 78.55 & 99.87 \\

    DOTA
      & 62.63 & 82.15
      & 71.52 & 93.39
      & 69.37 & 90.88
      & 69.56 & 90.82
      & 68.27 & 89.31 \\

    \addlinespace[2pt]
    \cmidrule(lr){1-11}
    \addlinespace[2pt]

    RRC-only
      & 78.50 & {\bfseries 100.00}
      & 75.54 & {\bfseries 100.00}
      & 75.02 & 99.98
      & 76.81 & {\bfseries 100.00}
      & 76.47 & {\bfseries 100.00} \\

    SECO
      & 78.91 & {\bfseries 100.00}
      & 78.82 & {\bfseries 100.00}
      & 78.24 & {\bfseries 99.99}
      & 78.80 & {\bfseries 100.00}
      & 78.69 & {\bfseries 100.00} \\

    \bottomrule
  \end{tabular}
\caption{
Additional cross-dataset open-set results with Food101 and
Stanford Cars as the ID datasets. Each external OOD source is
mixed with the corresponding ID stream at a 1:1 image ratio.
Results report HOS and AUROC (\%), and Avg. denotes the
arithmetic mean over the four OOD sources. The best result in
each column within each ID setting is shown in bold.
}
  \label{tab:food101_cars_results}
\end{table*}

%% file: tabs/appendix/RCC_ABLATION.tex
\begin{table*}[htbp]
  \centering
  \small
  \setlength{\tabcolsep}{2.5pt}
  \renewcommand{\arraystretch}{1.08}
\begin{tabular}{
@{}
l
*{12}{r}
@{}
}
\toprule
\multirow{2}{*}{\textbf{Method}}
& \multicolumn{2}{c}{\textbf{ImageNet}}
& \multicolumn{2}{c}{\textbf{Aircraft}}
& \multicolumn{2}{c}{\textbf{Caltech101}}
& \multicolumn{2}{c}{\textbf{Cars}}
& \multicolumn{2}{c}{\textbf{DTD}}
& \multicolumn{2}{c}{\textbf{EuroSAT}} \\
\cmidrule(lr){2-3}
\cmidrule(lr){4-5}
\cmidrule(lr){6-7}
\cmidrule(lr){8-9}
\cmidrule(lr){10-11}
\cmidrule(lr){12-13}
& \textbf{HOS} & \textbf{AUROC}
& \textbf{HOS} & \textbf{AUROC}
& \textbf{HOS} & \textbf{AUROC}
& \textbf{HOS} & \textbf{AUROC}
& \textbf{HOS} & \textbf{AUROC}
& \textbf{HOS} & \textbf{AUROC} \\
\midrule
$R_G$-only
& 23.49
& 76.01
& 21.17
& \textbf{61.20}
& 77.39
& \textbf{92.59}
& 36.86
& 85.81
& 47.77
& 69.10
& 53.65
& 85.79 \\

$D_L$-only
& \textbf{60.88}
& 76.10
& 26.11
& 60.68
& 81.78
& 92.12
& 66.24
& 89.10
& \textbf{50.23}
& 68.56
& \textbf{59.02}
& \textbf{87.50} \\

RRC
& 60.48
& \textbf{76.29}
& \textbf{26.58}
& 60.89
& \textbf{85.38}
& 92.47
& \textbf{66.36}
& \textbf{89.52}
& 49.28
& \textbf{69.14}
& 58.44
& 86.24 \\
\midrule
\midrule

\multirow{2}{*}{\textbf{Method}}
& \multicolumn{2}{c}{\textbf{Flowers102}}
& \multicolumn{2}{c}{\textbf{Food101}}
& \multicolumn{2}{c}{\textbf{Pets}}
& \multicolumn{2}{c}{\textbf{SUN397}}
& \multicolumn{2}{c}{\textbf{UCF101}}
& \multicolumn{2}{c}{\textbf{Average}} \\
\cmidrule(lr){2-3}
\cmidrule(lr){4-5}
\cmidrule(lr){6-7}
\cmidrule(lr){8-9}
\cmidrule(lr){10-11}
\cmidrule(lr){12-13}
& \textbf{HOS} & \textbf{AUROC}
& \textbf{HOS} & \textbf{AUROC}
& \textbf{HOS} & \textbf{AUROC}
& \textbf{HOS} & \textbf{AUROC}
& \textbf{HOS} & \textbf{AUROC}
& \textbf{HOS} & \textbf{AUROC} \\
\midrule
$R_G$-only
& 57.45
& 79.17
& 47.39
& 87.81
& 49.24
& 87.75
& 53.92
& 79.30
& 62.14
& 88.83
& 48.22
& 81.21 \\

$D_L$-only
& \textbf{68.33}
& 80.08
& 77.90
& 87.85
& 76.73
& 88.11
& 61.58
& 78.67
& 67.90
& 88.93
& 63.34
& 81.61 \\

RRC
& 67.57
& \textbf{80.20}
& \textbf{78.20}
& \textbf{88.68}
& \textbf{77.32}
& \textbf{88.17}
& \textbf{62.69}
& \textbf{79.61}
& \textbf{69.47}
& \textbf{88.95}
& \textbf{63.80}
& \textbf{81.83} \\
\bottomrule
\end{tabular}\caption{Per-dataset ablation of the two components in
Retention--Risk Competition (RRC) across 11 benchmarks.
$R_G$-only retains only the global known-space retention term
$R_G$, $D_L$-only uses only the local exit-risk term $D_L$, and
RRC combines both components. The final two columns report
the average performance over all datasets. The best result
in each column is shown in bold.}
\label{appendix:rrc_ablation_details}\end{table*}

%% file: tabs/different_backbone.tex
\begin{table}[h]
\centering
\small
\renewcommand{\arraystretch}{1}
\scalebox{0.80}{
    \begin{tabular}{ccccccc}
    \toprule
    \multirow{2}[2]{*}{\textbf{Method}}
    & \multicolumn{2}{c}{\textbf{RN50}}
    & \multicolumn{2}{c}{\textbf{B/32}}
    & \multicolumn{2}{c}{\textbf{L/14}}\\
    \cmidrule(lr){2-3}
    \cmidrule(lr){4-5}
    \cmidrule(lr){6-7}
    & \textbf{HOS} & \textbf{AUROC}
    & \textbf{HOS} & \textbf{AUROC}
    & \textbf{HOS} & \textbf{AUROC} \\
    \midrule
    MCM & 54.62 & 68.01 & 58.01 & 72.17 & 65.96 & 77.82\\
    MaxLogit & 53.75 & 73.92 & 56.67 & 76.81 & 66.29 & 84.02\\
    Energy & 51.67 & 72.71 & 54.68 & 75.49 & 64.95 & 83.53\\
    ROSITA & 48.24 & 71.03 & 57.19 & 76.88 & 67.53 & 84.09\\
    DOCO-CLIP & 31.77 & 55.92 & 53.69 & 76.26 & 61.75 & 80.90\\
    
    \hdashline
    \textbf{RRC-only} & 56.74 & 76.94 & 59.76 & 78.92 & 69.35 & 85.73\\
    \textbf{SECO} & \textbf{57.35} & \textbf{77.59}
    & \textbf{60.74} & \textbf{79.70}
    & \textbf{70.59} & \textbf{86.66}\\
    \bottomrule
    \end{tabular}
}
\caption{Performance comparison with different CLIP backbones.}
\label{tab:backbone}
\end{table}

%% file: tabs/appendix/unknown_ratio.tex
\begin{table*}[t]
\centering
\small
\setlength{\tabcolsep}{2.5pt}
\renewcommand{\arraystretch}{1.05}
\resizebox{\textwidth}{!}{
\begin{tabular}{l*{7}{cc}}
\toprule
\multirow{2}{*}{Method}
& \multicolumn{2}{c}{10\%}
& \multicolumn{2}{c}{20\%}
& \multicolumn{2}{c}{30\%}
& \multicolumn{2}{c}{40\%}
& \multicolumn{2}{c}{50\%}
& \multicolumn{2}{c}{60\%}
& \multicolumn{2}{c}{70\%} \\
\cmidrule(lr){2-3}\cmidrule(lr){4-5}\cmidrule(lr){6-7}
\cmidrule(lr){8-9}\cmidrule(lr){10-11}\cmidrule(lr){12-13}\cmidrule(lr){14-15}
& HOS & AUROC & HOS & AUROC & HOS & AUROC & HOS & AUROC
& HOS & AUROC & HOS & AUROC & HOS & AUROC \\
\midrule
MCM
& 55.82 & 68.57 & 56.49 & 69.20 & 56.37 & 69.01 & 56.51 & 69.10
& 56.66 & 69.05 & 56.41 & 68.94 & 55.49 & 69.05 \\
MaxLogit
& 52.20 & 75.53 & 54.21 & 75.45 & 55.60 & 75.54 & 56.41 & 75.53
& 56.76 & 75.51 & 56.63 & 75.42 & \textbf{56.13} & 75.40 \\
Energy
& 50.17 & 74.39 & 51.98 & 74.25 & 53.41 & 74.37 & 54.33 & 74.35
& 54.69 & 74.36 & 54.55 & 74.28 & 53.36 & 74.19 \\
ROSITA
& 54.01 & 75.52 & 55.67 & 75.45 & 56.54 & 75.58 & 56.70 & 75.38
& 56.27 & 75.06 & 56.18 & 75.11 & 54.54 & 74.36 \\
AdaND
& 24.58 & 54.95 & 23.67 & 57.24 & 23.66 & 58.42 & 25.50 & 58.61
& 30.29 & 59.49 & 34.74 & 59.93 & 39.24 & 59.80 \\
DOCO-CLIP
& 53.03 & 75.61 & 54.59 & 75.54 & 55.53 & 76.02 & 55.81 & 76.32
& 55.65 & 75.66 & 55.17 & 75.84 & 54.13 & 75.47 \\
\hdashline
RRC-only
& 58.91 & \textbf{79.78} & 60.03 & 80.21 & 59.06 & 80.07 & 57.60 & 79.98
& 55.42 & 79.99 & 52.83 & \textbf{79.96} & 50.10 & \textbf{79.95} \\
SECO
& \textbf{59.10} & 79.34 & \textbf{60.77} & \textbf{81.30}
& \textbf{60.47} & \textbf{80.96} & \textbf{60.42} & \textbf{80.73}
& \textbf{58.88} & \textbf{80.11} & \textbf{57.23} & 79.03 & 55.16 & 77.73 \\
\bottomrule
\end{tabular}
}
\caption{Performance under different unknown-image ratios. We fix the lexicographic
25\% class split and report mean HOS and AUROC (\%) over Caltech101, DTD,
FGVC Aircraft, Stanford Cars, SUN397, and UCF101. Bold indicates the best
result in each column.}
\label{tab:unknown_ratio}
\end{table*}

%% file: tabs/appendix/memory_purity.tex
\begin{table}[t]
\centering
\small
\setlength{\tabcolsep}{4.0pt}
\renewcommand{\arraystretch}{1.08}
\resizebox{\columnwidth}{!}{\begin{tabular}{lccc}
\toprule
\textbf{Variant} &
\shortstack{\textbf{Known-memory}\\\textbf{purity}} &
\shortstack{\textbf{Unknown}$\rightarrow$\textbf{known}\\\textbf{contamination}} &
\shortstack{\textbf{Unknown-memory}\\\textbf{purity}} \\
\midrule
$C^{+},D^{-}$ & 68.10 & 10.07 & 54.91 \\
$C^{+},D^{+}$ & \textbf{73.44} & \textbf{7.13} & \textbf{56.12} \\
\bottomrule
\end{tabular}
}
\caption{Memory-purity audit under strictly causal online inference.
$C$ denotes support-contrast gating, and $D$ denotes danger-aware memory
admission. Ground-truth labels are used only for post-hoc evaluation.
All values are macro averages over 11 datasets (\%).}
\label{tab:memory_purity}
\end{table}

%% file: tabs/appendix/time_mem.tex
\begin{table}[t]
\centering
\small
\setlength{\tabcolsep}{2.2pt}
\renewcommand{\arraystretch}{1.08}
\begin{tabular}{lrrrr}
\toprule
\textbf{Method} & \textbf{Time (s)} & \textbf{ms/img} & \textbf{GPU (MB)} & \textbf{CPU PSS (MB)} \\
\midrule
SECO & 30.46 & 18.00 & 804  & 2329 \\
ROSITA          & 53.00 & 31.32 & 1310 & 1758 \\
AdaND         & 58.23 & 34.42 & 1258 & 2338 \\
DOCO-CLIP            & 42.92 & 25.37 & 4602 & 3326 \\
TPT   & 597.29 & 353.01 & 1824 & 3208 \\
\bottomrule
\end{tabular}
\caption{End-to-end efficiency comparison on DTD with CLIP ViT-B/16. GPU and CPU PSS denote the peak memory of each method's process tree. Our time includes image feature encoding and cache construction. }
\label{tab:efficiency}
\end{table}